\documentclass[10pt,twocolumn,letterpaper]{article}

\usepackage[pagenumbers]{cvpr}

\usepackage[utf8]{inputenc}
\usepackage[T1]{fontenc}

\usepackage{amsmath}
\usepackage{amsfonts}
\usepackage{amssymb}
\usepackage{amsthm}

\newtheorem{proposition}{Proposition}

\usepackage{graphicx}
\graphicspath{{./}}

\usepackage{booktabs}
\usepackage{makecell}
\usepackage{subcaption}
\usepackage{adjustbox}
\usepackage{colortbl}
\usepackage{placeins}

\usepackage{algorithm}
\usepackage{algpseudocode}

\usepackage{xcolor}
\usepackage{enumitem}
\usepackage{microtype}

\definecolor{BrickRed}{RGB}{203,65,84}
\definecolor{trolleygrey}{RGB}{128,128,128}

\definecolor{te}{RGB}{200,80,40}

\definecolor{acs}{RGB}{20,128,255}

\usepackage{etoolbox}
\newcommand{\QualImgsApp}{0000,0001}
\newcommand{\QualW}{0.128\textwidth}
\newcommand{\QualPath}{images_figure}

\newcommand{\QI}[4]{\includegraphics[width=\QualW]{\QualPath/#1/#2/img#3_#4.pdf}}
\newcommand{\QualAddRow}[1]{%
  \xappto\QualRowsTmp{%
    \noexpand\QI{\QualE}{\QualB}{#1}{clean} &
    \noexpand\QI{\QualE}{\QualB}{#1}{noisy} &
    \noexpand\QI{\QualE}{\QualB}{#1}{restored} &
    \noexpand\QI{\QualE}{d3ip}{#1}{restored} &
    \noexpand\QI{\QualE}{weak50}{#1}{restored} &
    \noexpand\QI{\QualE}{em}{#1}{restored} &
    \noexpand\QI{\QualE}{\QualR}{#1}{restored} \noexpand\\[2pt]}}
\newcommand{\QualRows}[4]{%
  \gdef\QualRowsTmp{}%
  \xdef\QualE{#1}\xdef\QualB{#2}\xdef\QualR{#3}%
  \edef\QualList{#4}%
  \expandafter\forcsvlist\expandafter\QualAddRow\expandafter{\QualList}%
  \QualRowsTmp}

\newcommand{\QualHead}[1]{%
  \scriptsize Ground truth & \scriptsize $A^\top y$ & \scriptsize #1 & \scriptsize D3IP (online) &
  \scriptsize INO (50 it.) & \scriptsize EM-Flow & \scriptsize \textbf{RAMP (ours)} \\[2pt]}
\newcommand{\QualProb}[1]{\multicolumn{7}{l}{\scriptsize\emph{#1}} \\[1pt]}

\newcommand{\UncondRow}[2]{%
  \includegraphics[width=#2]{\QualPath/uncond/#1/base.pdf} &
  \includegraphics[width=#2]{\QualPath/uncond/#1/d3ip.pdf} &
  \includegraphics[width=#2]{\QualPath/uncond/#1/em.pdf} &
  \includegraphics[width=#2]{\QualPath/uncond/#1/ramp.pdf}}

\definecolor{cvprblue}{rgb}{0.21,0.49,0.74}
\usepackage[
    pagebackref,
    breaklinks,
    colorlinks,
    allcolors=cvprblue
]{hyperref}

\def\confName{CVPR}
\def\confYear{2027}

\title{Realigning Generative Priors for Mismatched Inverse Problems}

\author{
Timofey Efimov\\
Carnegie Mellon University
\and
Aswin C. Sankaranarayanan\\
Carnegie Mellon University
}

\begin{document}

\twocolumn[{%
\renewcommand\twocolumn[1][]{#1}%
\maketitle
\begin{center}
    \centering
    \vspace{-1.5em}
    \includegraphics[width=\textwidth]{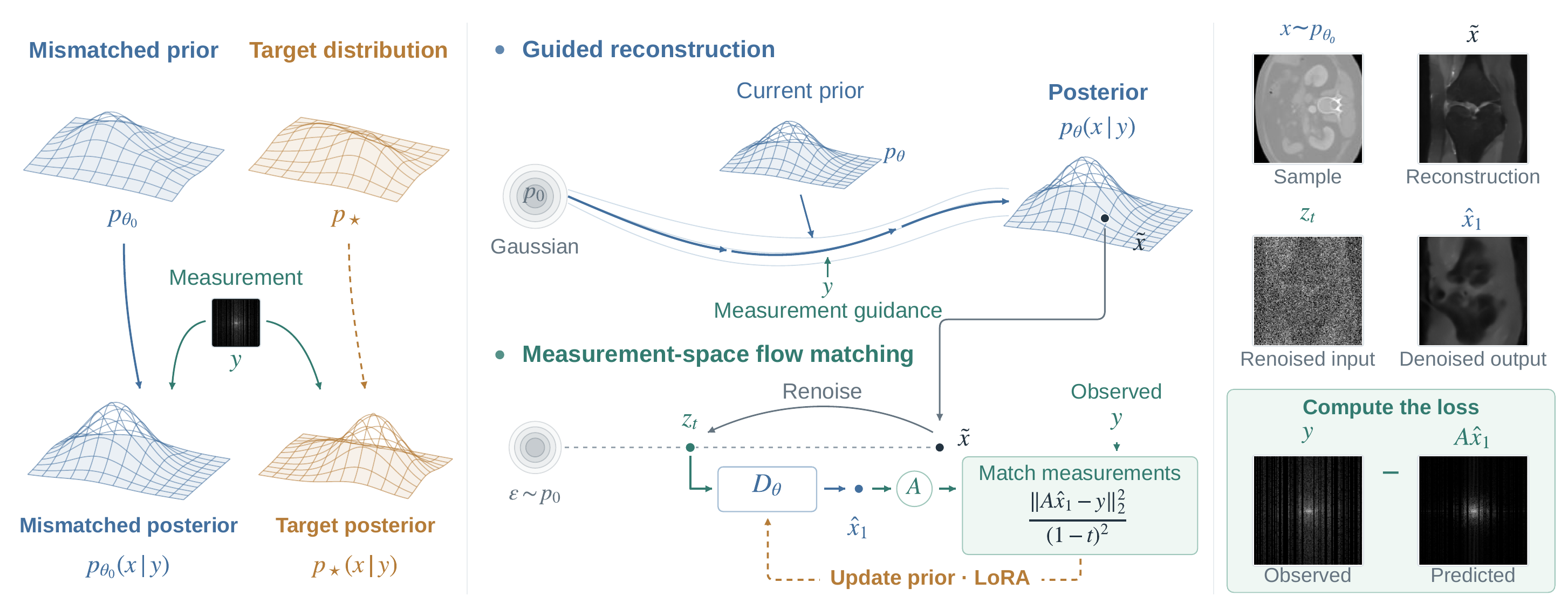}
    \captionof{figure}{\textbf{Overview of RAMP.} Left: a mismatched prior $p_{\theta_0}$ serves as poor regularization for reconstructing measurement $y$ from the target distribution $p_\star$. Middle: RAMP first reconstructs each measurement with a flow-based solver under the current prior $p_\theta$. It then renoises the reconstruction $\tilde{x}$ to $z_t$, denoises it in one step with $D_\theta$, and updates the adapter so that the prediction $\hat{x}_1$ matches the measurement after applying $A$. Right: the corresponding images for a chest-CT prior, aligned to better reconstruct knee MRI images.}
    \label{fig:teaser}
\end{center}%
}]

\begin{abstract}
Generative models have achieved remarkable success in image reconstruction,
serving as strong priors for solving ill-posed inverse problems. However,
most algorithms assume that the distribution captured by the generative prior
is the same as the distribution of the images that we try to reconstruct. This
assumption often fails in real-world applications, including scientific and
medical imaging, where clean data from the target distribution are limited and training a
specialized prior for each domain can be computationally prohibitive.
In this work, we propose Realignment of Mismatched
Priors (RAMP), an efficient algorithm that aligns an existing mismatched
generative prior using only a limited number of measurements from the
target distribution. RAMP realigns the prior offline through a measurement-space
alignment objective, producing a better prior for downstream inverse
problems on the target distribution. We show that fitting the measurements avoids reinforcing the bias of the mismatched prior, and that the shared adapter partially recovers the content that the forward model does not observe. The aligned prior is reused at no test-time cost and transfers to forward models that were not used for alignment. We validate RAMP across several models and datasets, showing consistent gains on a range of inverse problems, including compressed sensing, phase retrieval, computed tomography, and magnetic resonance imaging.
\end{abstract}

\section{Introduction}

Flow-based and diffusion generative models~\citep{ho2020denoising, song2020score, liu2022flow, lipman2022flow} have emerged as powerful learned priors for solving inverse problems, enabling reconstruction algorithms~\citep{chung2022diffusion, kawar2022denoising,xu2024provably} with state-of-the-art performance across biomedical imaging~\citep{chung2024deep, song2021solving, jalal2021robust, chung2022score}, materials science~\citep{hossain2026regularizing, li2024microscopy}, and seismic imaging~\citep{durall2023deep}. Given measurements
\begin{equation}
\label{eq:gauss_forward}
y = Ax^\star + \eta, \qquad \eta \sim \mathcal{N}(0, \sigma^2 I_m),
\end{equation}
with a known forward model $A \in \mathbb{R}^{m \times d}$ that is typically rank-deficient ($m < d$), the goal is to reconstruct the ground-truth signal $x^\star \in \mathbb{R}^d$. Since the measurements alone are insufficient to determine $x^\star$, reconstruction algorithms use a learned generative prior $p_\theta(x)$ to regularize the ill-posed problem.

This paradigm implicitly assumes that $p_\theta$ matches the target data distribution $p_\star$ that $x^{\star}$ is sampled from. In real-world applications, due to domain shift and limited training data, practitioners resort to a mismatched prior that deviates from $p_\star$, yielding posteriors that oversmooth, hallucinate, or produce structurally inconsistent reconstructions~\citep{chung2022score, barbano2025steerable, renaud2024plug, gottschling2025troublesome, guan2024solving}. The problem is especially relevant in scientific and biomedical imaging: generative models trained predominantly on healthy brains may fail to reconstruct tumors, and computed tomography datasets vary substantially across scanners and acquisition protocols, making a single prior impractical. Retraining domain-specific priors for every setting is computationally expensive and requires potentially scarce training data, so a natural alternative is to align a mismatched but informative prior to the target setting~\citep{chung2024deep, barbano2025steerable, hu2025test, efimov2026cross}. Existing alignment methods, however, are limited: they either require large amounts of clean training data, overfit to individual measurements, or learn the prior from measurements from scratch, requiring significantly more measurements. This brings us to the question our work addresses:

\vspace{2pt}
{\centering\textit{Can a mismatched generative prior be steered toward the true data distribution using only a limited number of measurements from the target domain?}\par}
\vspace{2pt}

\paragraph{Contributions.}

We answer this question in the affirmative by proposing \textbf{RAMP} (Realignment of Mismatched Priors), an algorithm for aligning pretrained generative priors using degraded measurements from the target distribution (Figure~\ref{fig:teaser}). Our contributions can be summarized as follows, where we focus on the flow prior due to its computational efficiency.
\begin{itemize}
\item We develop a two-stage algorithm. We first collect the reconstructions of the measurements with the current prior, and then perform measurement-space flow matching on the noised reconstructions.
A reconstruction is reliable only in the directions observed by the measurements. The measurement-space loss therefore gives indirect access to the ground truth and connects to the fundamentals of flow matching, whereas an image-space loss takes the null-space completions of the mismatched prior as its targets.

\item We show how the low-dimensional adapter couples the measured part of the signal with the null space, which allows recovering parts of the null space from measurements only, both in a Gaussian model and on test reconstructions, where RAMP removes about a third of the unmeasured error for compressed sensing and CT.

\item We show that the alignment can be done effectively with the order of a few hundred to a thousand measurements, on natural and medical images and across many inverse problems, including nonlinear phase retrieval. RAMP improves the unaligned solvers in all experiments, by up to $2.5$\,dB in PSNR on natural images and by $3.0$\,dB when a chest-CT prior is applied to knee MRI, and outperforms the competing methods in most settings.

\end{itemize}

\section{Background and Problem Setup}
\label{sec:background}

\subsection{Flow matching}
\label{subsec:flow_matching}
Flow matching~\citep{lipman2022flow, liu2022flow} learns a velocity field $f_\theta : \mathbb{R}^d \times [0,1] \to \mathbb{R}^d$ that transports noise to data. An image is generated by integrating $\mathrm{d}x_t/\mathrm{d}t = f_\theta(x_t, t)$ from a noise sample.
Let $x_0 \sim p_0$ denote a noise sample, with $p_0 = \mathcal{N}(0, I_d)$, and $x_1 \sim p_1$ an image from the data distribution $p_1$.
Throughout the paper, \emph{flow time} $t$ runs from noise at $t = 0$ to clean data at $t = 1$.
For training, flow matching pairs each image $x_1$ with an independent noise sample $x_0$, connects them by the straight line $x_t = (1-t)x_0 + t x_1$, and regresses $f_\theta(x_t, t)$ onto the velocity of this line, $x_1 - x_0$.

Following the velocity field $f_\theta(x, t)$ for the remaining flow time $1-t$ in a single step gives the \emph{prior denoiser}, an estimate of the clean image, $D_\theta(x, t) := x + (1-t)\,f_\theta(x, t)$.
The training objective can be written in terms of the denoiser:
\begin{equation}
    \mathcal{L}_{\text{CFM}}(\theta)
    = \mathbb{E}_{\,t,\,x_0,\,x_1}
      \!\left[\frac{\|D_\theta(x_t, t) - x_1\|^2}{(1-t)^2}\right],
    \label{eq:cfm_denoiser}
\end{equation}
with $t \sim \mathcal{U}[0,1]$.
Up to the weight $(1-t)^{-2}$, this is the denoising loss, so at the optimum the denoiser returns the posterior mean of the clean image given the noisy point, $D_\theta(x, t) = \mathbb{E}[x_1 \mid x_t = x]$~\citep{ho2020denoising}.
In practice, flow time is discretized by a \emph{noise schedule}, the uniform grid $t_n = n/N$ for $n = 0, \dots, N$.
The \emph{denoised prediction} at level $t_n$ is $\hat{x}_1(x_{t_n}) := D_\theta(x_{t_n}, t_n)$.

\subsection{Flow-based solvers for inverse problems}
\label{subsec:solvers}

Most flow-based solvers share a common structure: they move through the noise
schedule from $t_0 = 0$ to $t_N = 1$ by repeatedly applying a single \emph{solver step}
$\Psi$. Given the current noisy iterate $x_{t_n}$ and the
measurement $y$, one iteration of the solver forms the denoised prediction with the \emph{prior denoiser}, corrects it toward the measurement with a solver-specific \emph{data-consistency} step $\mathit{DC}_y$, and \emph{renoises} it to the next level with $\mathcal{R}_{t}(x, \varepsilon) = (1-t)\,\varepsilon + t\,x$:
\begin{equation}
  x_{t_{n+1}} = \Psi(x_{t_n}, y)
  := \mathcal{R}_{t_{n+1}}\!\big( \mathit{DC}_y( D_\theta(x_{t_n}, t_n) ),\, \varepsilon \big),
  \label{eq:solver_step}
\end{equation}
with $\varepsilon \sim p_0$.

Starting from $x_{t_0} = \varepsilon \sim p_0$, the \emph{reconstruction solver} iterates $\Psi$ and returns the denoised prediction at the last level, $x_{t_N} := D_\theta(x_{t_{N-1}}, t_{N-1})$.
We write $\mathcal{S}_\theta(y;\xi) := x_{t_N}$ for this \emph{reconstruction} of $y$, where $\xi$ collects the noise of the solver.

Among the flow-based inverse problem solvers~\citep{zhang2024flow, pourya2026flower, martin2025pnp, ben2024d, pokle2023training},
we adopt two state-of-the-art methods, PnP-Flow~\citep{martin2025pnp} and FLOWER~\citep{pourya2026flower}, which differ in the data-consistency step $\mathit{DC}_y$: a single gradient step on the data-fidelity term for PnP-Flow, and a proximal/posterior-mean update for FLOWER (App.~\ref*{app:solvers}).

\subsection{Problem formulation}
\label{sec:realign}
Formally, we are given a pretrained flow model $f_{\theta_0}$, a known forward model $A$, and a collection of $M$ measurements of images from a target distribution $p_\star$:
\begin{equation}
y^{(i)} = A x^{(i)} + \eta^{(i)}, \qquad x^{(i)} \stackrel{\text{i.i.d.}}{\sim} p_\star, \qquad i = 1, \dots, M.
\label{eq:problem}
\end{equation}
The target distribution $p_\star$ can be different from the distribution $p_{\theta_0}$ that the pretrained flow model $f_{\theta_0}$ induces. If the mismatched prior is used directly, the resulting posterior $\tilde{p}(x_1 \mid y) \propto p_{\theta_0}(x_1) \exp\!\big(\!-\tfrac{1}{2\sigma^2}\|Ax_1 - y\|^2\big)$ can deviate substantially from the target posterior $p_\star(x_1 \mid y)$.
The measurements constrain only the row-space component of $x_1$, but carry no information in the null space of $A$; hence, the prior supplies the null-space component of the solution entirely.
We also have no clean samples from $p_\star$ to train the prior directly.

We split the measurements into an \emph{alignment set} and a disjoint \emph{test set}.
Our goal is to fine-tune $f_{\theta_0}$ on the alignment set only,
using low-rank adaptation (LoRA)~\citep{hu2021lora} with adapter parameters $\phi$ and effective weights $\theta=\theta(\phi)$, so that the realigned
prior $p_{\theta}$ better matches $p_\star$, i.e., it gives better reconstructions of the test measurements with the same solver and without further weight updates.
Note that our goal is not to learn the target distribution itself, but to find a prior that solves inverse problems on it well. Such a prior does not have to capture $p_\star$ perfectly.

\subsection{Related work}
\label{subsec:related}
Mismatched priors can perform nearly as well as in-domain ones when the measurements are highly informative, but fail when the problem is more ill-posed~\citep{jia2026weak, gottschling2025troublesome, renaud2024plug, guan2024solving}. Our work focuses on the more ill-posed settings, where the initial prior can be helpful. Initial-noise optimization (INO)~\citep{jia2026weak} keeps a mismatched prior fixed and optimizes the initial noise of a few-step sampler to fit each measurement.
Deep-image-prior methods such as SCD and D3IP~\citep{barbano2025steerable, chung2024deep}, as well as patch-based test-time adaptation~\citep{hu2025test}, update the weights in the reconstruction process and overfit to the test image on purpose.
Ambient-diffusion~\citep{daras2023ambient, aali2025ambient} and GSURE-based training~\citep{kawar2023gsure} learn a prior from corrupted data from scratch. They do not have a reconstruction step where the current prior is used to estimate the images, which differs significantly from our approach, and they require large amounts of less ill-posed data. Expectation--maximization (EM) methods~\citep{bai2024expectation, bai2025learning, rozet2024learning} also learn the prior from scratch. They do it by alternating between reconstructing the measurements under the current model and refitting the model to these reconstructions.
Both families require $25$k to $50$k measurements, typically with a different forward model per sample to make the model generalize. RAMP instead aligns a pretrained prior of a related domain with a few hundred to about a thousand measurements from a single type of forward model (App.~\ref*{app:related}).

\section{Proposed algorithm: RAMP}
\label{sec:ramp}

We now present \textit{RAMP}, which uses the alignment measurements~\eqref{eq:problem} to align the mismatched flow model $f_{\theta_0}$ with the target distribution (Section~\ref{sec:realign}).
A reconstruction agrees with its measurement in the row space of $A$, but its null-space content comes from the current prior and is unreliable under mismatch.
RAMP therefore uses the reconstructions only as network inputs and takes the measurements as regression targets.

\begin{figure*}[t]
    \centering
    \includegraphics[width=0.94\textwidth]{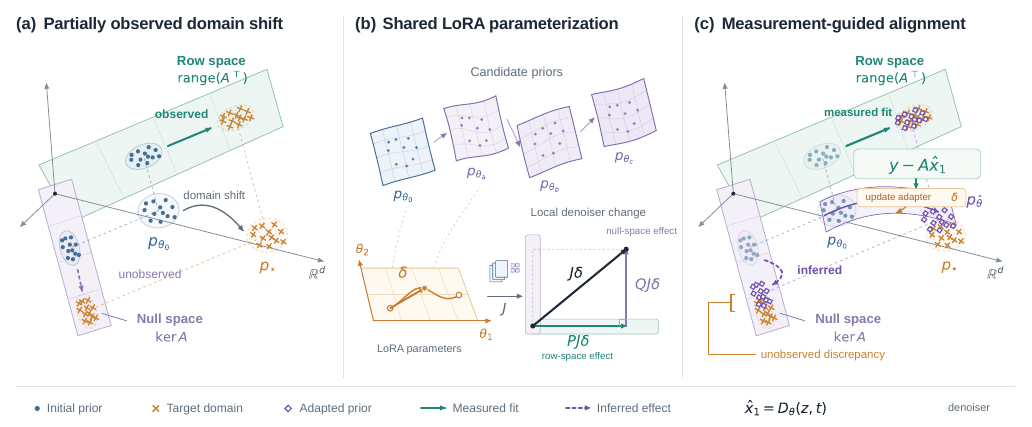}
\caption{
    \textbf{Coupling of the measured part and the null space through shared adapters.}
    \textbf{(a)} The measurements constrain the shift between the pretrained prior (dots) and the target distribution (crosses) in $\operatorname{range}(A^\top)$, but not in $\ker(A)$.
    \textbf{(b)} An adapter update $\delta$ changes the denoiser by $J\delta$. Its row-space and null-space components, $PJ\delta$ and $QJ\delta$, come from the same update, where $P=A^\dagger A$ and $Q=I-P$.
    \textbf{(c)} RAMP updates the adapter with the residual $y-A\hat{x}_1$, where $\hat{x}_1=D_\theta(z_t,t)$.
}
    \label{fig:ramp_coupling}
\end{figure*}

\subsection{Description}
\label{subsec:description}

The algorithm has two stages, \emph{reconstruction} and \emph{measurement-supervised alignment}, summarized in Figure~\ref{fig:teaser} and Algorithm~\ref{alg:ramp}.

\begin{algorithm}[t]
\caption{RAMP: Alignment of mismatched prior from degraded measurements}
\label{alg:ramp}
\begin{algorithmic}[1]
\Statex \textbf{Inputs:} measurements $\{y^{(i)}\}_{i=1}^{M}$, forward model $A$, mismatched flow model $f_{\theta_0}$.
\Statex \textbf{Parameters:} solver steps $N$, batch size $B$, renoising levels $K$, learning rate $\tau$, outer iterations $I$.
\State $\phi \gets \phi_0$
\For{iteration $=1,\ldots,I$}
    \State Sample batch $\mathcal{B} \subset \{1,\ldots,M\}$ with $|\mathcal{B}|=B$
    \State Sample solver noise $\xi^{(i)}$ for $i\in\mathcal{B}$
    \Statex \hspace*{\algorithmicindent}\textit{Stage 1: reconstruction}
    \State Compute $\tilde{x}^{(i)}$ via \eqref{eq:reconstruction} for $i\in\mathcal{B}$ \Comment{no gradient}
    \Statex \hspace*{\algorithmicindent}\textit{Stage 2: measurement-supervised alignment}
    \For{$k = 1$ to $K$}
        \State Renoise $\tilde{x}^{(i)}$ to $z_k^{(i)}$ via \eqref{eq:renoise} for $i\in\mathcal{B}$
        \State Compute $\hat{x}_1(z_k^{(i)})$ via \eqref{eq:prior_sample} for $i\in\mathcal{B}$
    \EndFor
    \State Compute $\mathcal{L}(\theta(\phi))$ via \eqref{eq:empirical_objective}
    \State $\phi \gets \phi-\tau\nabla_\phi\mathcal{L}(\theta(\phi))$
\EndFor
\State \Return aligned weights $\theta(\phi)$
\end{algorithmic}
\end{algorithm}

First, each measurement in the batch is reconstructed with the solver of Section~\ref{subsec:solvers} under the current parameters $\theta$, and only the final output is kept:
\begin{equation}
\tilde{x}^{(i)}=\mathrm{sg}\big(\mathcal{S}_\theta(y^{(i)};\xi^{(i)})\big),
\label{eq:reconstruction}
\end{equation}
where $\mathrm{sg}$ is the stop-gradient operator, i.e., the solver is not differentiated.
Second, each reconstruction is renoised at $K$ levels of the solver schedule with independent noise:
\begin{equation}
\begin{aligned}
z_k^{(i)} &= t_{n_k}\tilde{x}^{(i)}+(1-t_{n_k})\varepsilon_k,\\
n_k &\sim\mathcal{U}\{0,\ldots,N-1\},\qquad \varepsilon_k\sim p_0.
\end{aligned}
\label{eq:renoise}
\end{equation}
Third, the denoiser is applied once to each renoised state:
\begin{equation}
\hat{x}_1\big(z_k^{(i)}\big)=D_\theta\big(z_k^{(i)},t_{n_k}\big).
\label{eq:prior_sample}
\end{equation}

\paragraph{Alignment objective.}
In the absence of ground-truth images, we compare the predictions with the measurements after applying $A$, averaging over the batch and the renoising levels:
\begin{equation}
\mathcal{L}(\theta)=\frac{1}{BK}
\sum_{i\in\mathcal{B}}\sum_{k=1}^{K}
\frac{\big\|A\hat{x}_1(z_k^{(i)})-y^{(i)}\big\|_2^2}
     {(1-t_{n_k})^2}.
\label{eq:empirical_objective}
\end{equation}
Only the LoRA parameters $\phi$ are updated; the pretrained weights remain frozen. For nonlinear forward models, the prediction is passed through the corresponding nonlinear map instead of a matrix $A$.

\subsection{RAMP is flow matching in measurement space}
\label{subsec:objective}

For a linear forward model $A$, the objective~\eqref{eq:empirical_objective} is directly connected to flow matching.
Substituting $D_\theta(z,t)=z+(1-t)f_\theta(z,t)$ gives
\begin{equation}
\frac{\|AD_\theta(z,t)-y\|^2}{(1-t)^2}
=\left\|Af_\theta(z,t)-\frac{y-Az}{1-t}\right\|^2.
\label{eq:projected_fm}
\end{equation}
If the reconstruction is consistent with its measurement, $A\tilde{x}=y$, the target on the right-hand side is $A(\tilde{x}-\varepsilon)$, i.e., the measured part of the conditional flow velocity along the renoising path.
Therefore, RAMP performs flow matching in measurement space: the flow-matching error is restricted to the row space for row-orthonormal $A$, and weighted by $A^\top A$ for general linear $A$ (App.~\ref*{app:analysis}).

We next show that the measurements are the right regression targets under the target data distribution. Let $x_1\sim p_\star$, $y=Ax_1+\eta$, and $z=tx_1+(1-t)\varepsilon$, where $\eta$ is zero-mean and independent of $x_1$, $\varepsilon\sim p_0$ is independent of $(x_1,\eta)$, and all quantities below have finite second moments.

\begin{proposition}[Population regression target for linear measurements]
\label{prop:unbiased}
For a fixed $t<1$, define $D_\star(z,t)=\mathbb{E}_\star[x_1\mid z,t]$ under the joint law above. Then
\begin{equation}
\begin{aligned}
\mathbb{E}\|AD_\theta(z,t)-y\|^2
&=\mathbb{E}\|A(D_\theta-D_\star)(z,t)\|^2\\
&\quad+C(t),
\end{aligned}
\label{eq:measured_regression}
\end{equation}
where $C(t)$ is independent of $\theta$. The identity also holds after weighting by any nonnegative $w(t)$ and averaging over the finite renoising grid.
\end{proposition}

Hence, in this idealized case, fitting the measurements fits the target denoiser in the directions measured by $A$.
In RAMP, this joint law holds at $p_\theta=p_\star$ with an exact posterior sampler, which makes the target denoiser a fixed point of the population objective (App.~\ref*{app:analysis}).
Under mismatch the inputs $z$ are built from reconstructions, so Proposition~\ref{prop:unbiased} characterizes the loss and not the convergence of the iteration.

\subsection{Coupling the measured part and the null space through shared adapters}
\label{sec:mechanism}

The measurements do not determine the null-space content of the image (Figure~\ref{fig:ramp_coupling}(a)). The key idea is, however, that RAMP updates adapter parameters, and these act on the whole prediction.
Linearizing the denoiser around the current parameters $\bar\phi$ for a small update $\delta$ gives
\begin{equation}
D_{\theta(\bar\phi+\delta)}(z,t)\approx\bar D(z,t)+J(z,t)\delta,
\label{eq:local_adapter}
\end{equation}
where $\bar D=D_{\theta(\bar\phi)}$ and $J(z,t)=\partial D_{\theta(\phi)}(z,t)/\partial\phi\,\big|_{\bar\phi}$.
With $P=A^\dagger A$ and $Q=I-P$, the update changes the row-space part of the prediction by $PJ\delta$ and its null-space part by $QJ\delta$.
The two subspaces are orthogonal, but both changes are driven by the same $\delta$ (Figure~\ref{fig:ramp_coupling}(b)); we call this the \emph{coupling induced by the shared parameters}.
The residual $y-A\hat{x}_1$ drives this shared update (Figure~\ref{fig:ramp_coupling}(c)), and all images and noise levels contribute to it, so it can be well constrained although each individual inverse problem is ill-posed (App.~\ref*{app:analysis}).
The coupling does not guarantee that the null-space change has the correct direction; this depends on the pretrained prior and on the mismatch, and the recovery is in general partial, so we check it in a Gaussian model where all quantities are exact (Section~\ref{sec:gaussian_poc}) and by splitting the test error into its measured and unmeasured parts (Section~\ref{sec:ablations}).

Only adapter directions that affect the measurements can be learned successfully, so most of the parameters have to receive guidance from the measurements.
Since the networks are largely local, with weights shared across locations~\citep{kamb2024analytic}, it is enough that the measurements are spread over the image, in line with the conditions for learning from incomplete measurements~\citep{chen2021equivariant, tachella2023sensing}.
Compressed sensing, random inpainting, subsampled MRI and sparse-view CT satisfy this, whereas deblurring removes the high frequencies everywhere and leaves the corresponding directions unconstrained (Section~\ref{sec:natural}).

\subsection{Proof of concept: a Gaussian model}
\label{sec:gaussian_poc}

\begin{figure}[t]
\centering
\includegraphics[width=\columnwidth]{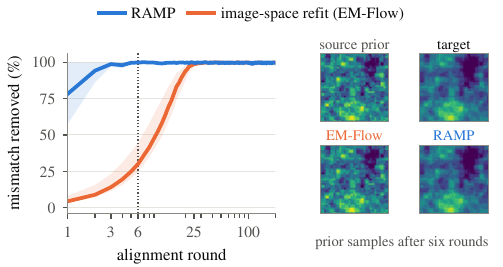}
\caption{Gaussian model with a texture mismatch, where $6\%$ of the image is measured. Left: share of the posterior mismatch removed after each alignment round (median over six forward models and three seeds, with the range over forward models). The dotted line marks six rounds. Right: samples of the priors from the same noise after six rounds.}
\label{fig:gaussian_rate}
\end{figure}

We demonstrate the coupling on a toy model where the denoiser and the posterior are available in closed form (App.~\ref*{app:gaussian}).
Images are Gaussian with a five-parameter prior: two parameters control the texture of the whole image and three control its mean.
These parameters play the role of the adapter, and we compare RAMP with refitting the prior to its own reconstructions in image space, as EM-Flow does (Section~\ref{sec:baselines}).
For a texture mismatch with $6\%$ of the image measured (Figure~\ref{fig:gaussian_rate}), RAMP removes $99.8\%$ of the posterior mismatch, and its null-space reconstructions match those of the target prior.
The image-space refit removes $30\%$ after the same six rounds and reaches the target only after about 25 rounds, against about three for RAMP, because in the null space its targets are the completions of its own prior.
A parameter that acts only on unobserved pixels is recovered by neither method.

\section{Experiments}
\label{sec:experiments}

In this section, we ask whether the aligned prior improves the reconstruction of the test measurements, how the gain depends on the forward model and on the mismatch, and whether it transfers to forward models that were not used for alignment.

\begin{table*}[t]
\centering
\caption{Quantitative results on natural images (PSNR/SSIM/LPIPS on the test images). We compare the \colorbox{gray!10}{unaligned solvers}, \colorbox{BrickRed!10}{alternative methods}, the \colorbox{orange!10}{training-free solver} INO~\citep{jia2026weak} with 50 and 100 iterations, and \colorbox{blue!10}{RAMP}. EM-Flow and D3IP use the stronger solver of each task. D3IP post-hoc is not ranked (\textsc{nan}: divergence). $^\dagger$Final iterate (App.~\ref*{app:implementation}). \textbf{Best}, \underline{second-best}.}
\label{tab:natural_large}
\setlength{\tabcolsep}{5.5pt}\renewcommand{\arraystretch}{0.80}\setlength{\aboverulesep}{0.25ex}\setlength{\belowrulesep}{0.35ex}
\resizebox{1.0\textwidth}{!}{%
\begin{tabular}{lccc@{\hskip 12pt}ccc@{\hskip 12pt}ccc@{\hskip 12pt}ccc}
\toprule
\rowcolor{white}
\multicolumn{1}{l}{Method / Task}
& \multicolumn{3}{c}{\thead{Random Inpainting}}
& \multicolumn{3}{c}{\thead{Compressed Sensing}}
& \multicolumn{3}{c}{\thead{Gaussian Deblurring}}
& \multicolumn{3}{c}{\thead{Phase Retrieval}} \\
\cmidrule(lr){2-4}\cmidrule(lr){5-7}\cmidrule(lr){8-10}\cmidrule(lr){11-13}
\rowcolor{white}
& PSNR$\uparrow$ & SSIM$\uparrow$ & LPIPS$\downarrow$
& PSNR$\uparrow$ & SSIM$\uparrow$ & LPIPS$\downarrow$
& PSNR$\uparrow$ & SSIM$\uparrow$ & LPIPS$\downarrow$
& PSNR$\uparrow$ & SSIM$\uparrow$ & LPIPS$\downarrow$ \\
\midrule
\multicolumn{13}{l}{\emph{CelebA prior $\rightarrow$ LSUN-Bedroom target}} \\
\midrule
\rowcolor{gray!10}
PnP-Flow (unaligned)
 & 22.94 & 0.6889 & 0.3449
 & 27.54 & 0.8164 & 0.2014
 & 25.99 & 0.7747 & 0.3272
 & 26.38 & 0.7817 & 0.2550 \\
\rowcolor{gray!10}
FLOWER (unaligned)
 & 21.78 & 0.6836 & 0.2790
 & 19.01 & 0.5939 & 0.4713
 & 29.27 & 0.8737 & 0.1769
 & 24.17 & 0.7506 & 0.2465 \\
\rowcolor{BrickRed!10}
EM-Flow
 & 22.98 & 0.6784 & 0.3765
 & 26.88$^\dagger$ & 0.7950 & 0.2404
 & 28.51$^\dagger$ & 0.8581 & 0.2216
 & 25.47$^\dagger$ & 0.7511 & 0.3033 \\
\rowcolor{BrickRed!10}
D3IP (online)
 & 13.17 & 0.2617 & 1.0348
 & \underline{28.16} & \underline{0.8253} & \underline{0.1240}
 & \underline{29.67} & \underline{0.8833} & \underline{0.1426}
 & \underline{28.83} & \underline{0.8541} & \underline{0.1216} \\
\rowcolor{BrickRed!10}
D3IP (post-hoc)
 & 12.33 & 0.2085 & 1.1695
 & 5.89 & 0.0131 & 1.3240
 & \underline{29.70} & \underline{0.8849} & 0.1440
 & 25.53 & 0.7616 & 0.1548 \\
\rowcolor{orange!10}
INO, 50 iters
 & 17.89 & 0.4641 & 0.5835
 & 17.93 & 0.4645 & 0.5858
 & 17.76 & 0.4513 & 0.5818
 & 16.99 & 0.4304 & 0.6058 \\
\rowcolor{orange!10}
INO, 100 iters
 & 20.13 & 0.5507 & 0.5023
 & 20.27 & 0.5505 & 0.5087
 & 19.94 & 0.5313 & 0.5206
 & 19.33 & 0.5160 & 0.5417 \\
\rowcolor{blue!10}
RAMP (PnP)
 & \textbf{24.71} & \underline{0.7713} & \underline{0.1798}
 & \textbf{29.35} & \textbf{0.8636} & \textbf{0.1054}
 & 27.13 & 0.8131 & 0.2140
 & \textbf{28.86} & \underline{0.8531} & 0.1425 \\
\rowcolor{blue!10}
RAMP (FLOWER)
 & \underline{24.25} & \textbf{0.7745} & \textbf{0.1632}
 & 24.76 & 0.7602 & 0.2042
 & \textbf{29.82} & \textbf{0.8850} & \textbf{0.1388}
 & 28.65 & \textbf{0.8624} & \textbf{0.1037} \\
\midrule
\multicolumn{13}{l}{\emph{AFHQ-Dog prior $\rightarrow$ AFHQ-Cat target}} \\
\midrule
\rowcolor{gray!10}
PnP-Flow (unaligned)
 & 23.47 & 0.6774 & 0.2472
 & 27.22 & \underline{0.7828} & 0.1932
 & 26.55 & 0.7500 & 0.2815
 & 28.29 & 0.8071 & 0.1871 \\
\rowcolor{gray!10}
FLOWER (unaligned)
 & 21.72 & 0.6336 & 0.2109
 & 22.91 & 0.6682 & 0.2476
 & \underline{29.35} & 0.8495 & 0.1828
 & 27.95 & 0.8140 & 0.1356 \\
\rowcolor{BrickRed!10}
EM-Flow
 & \underline{23.85} & 0.6715 & 0.3170
 & 26.75$^\dagger$ & 0.7548 & 0.2652
 & 28.94$^\dagger$ & 0.8394 & 0.2157
 & 27.33$^\dagger$ & 0.7714 & 0.2552 \\
\rowcolor{BrickRed!10}
D3IP (online)
 & 13.40 & 0.2080 & 0.9457
 & \underline{27.79} & \underline{0.7825} & 0.1531
 & 29.29 & \underline{0.8520} & \underline{0.1703}
 & 29.51 & 0.8430 & 0.1130 \\
\rowcolor{BrickRed!10}
D3IP (post-hoc)
 & 11.42 & 0.1062 & 1.1861
 & \textsc{nan} & \textsc{nan} & \textsc{nan}
 & 29.09 & 0.8490 & \underline{0.1637}
 & 16.30 & 0.3446 & 0.4581 \\
\rowcolor{orange!10}
INO, 50 iters
 & 19.67 & 0.4662 & 0.3403
 & 19.88 & 0.4709 & 0.3419
 & 19.64 & 0.4535 & 0.3394
 & 18.95 & 0.4375 & 0.3566 \\
\rowcolor{orange!10}
INO, 100 iters
 & 21.44 & 0.5417 & 0.2948
 & 21.98 & 0.5529 & 0.3000
 & 21.56 & 0.5273 & 0.3007
 & 21.14 & 0.5176 & 0.3175 \\
\rowcolor{blue!10}
RAMP (PnP)
 & \textbf{24.81} & \textbf{0.7378} & \underline{0.1550}
 & \textbf{29.03} & \textbf{0.8400} & \textbf{0.0981}
 & 27.53 & 0.7906 & 0.2268
 & \textbf{30.43} & \textbf{0.8726} & \underline{0.0881} \\
\rowcolor{blue!10}
RAMP (FLOWER)
 & 23.75 & \underline{0.7085} & \textbf{0.1458}
 & 25.73 & 0.7384 & \underline{0.1104}
 & \textbf{29.79} & \textbf{0.8623} & \textbf{0.1568}
 & \underline{30.15} & \underline{0.8673} & \textbf{0.0655} \\
\midrule
\multicolumn{13}{l}{\emph{CelebA prior (undertrained) $\rightarrow$ CelebA target}} \\
\midrule
\rowcolor{gray!10}
PnP-Flow (unaligned)
 & \underline{27.03} & \underline{0.8155} & 0.1198
 & 27.67 & 0.8114 & 0.1361
 & 28.35 & 0.8321 & 0.1698
 & 28.07 & 0.8186 & 0.1334 \\
\rowcolor{gray!10}
FLOWER (unaligned)
 & 24.17 & 0.7542 & 0.1197
 & 20.85 & 0.6655 & 0.2254
 & 31.68 & 0.9085 & 0.0950
 & 26.46 & 0.8014 & 0.1252 \\
\rowcolor{BrickRed!10}
EM-Flow
 & 26.52$^\dagger$ & 0.7951 & 0.1599
 & 26.55$^\dagger$ & 0.7791 & 0.1905
 & 30.57$^\dagger$ & 0.8907 & 0.1307
 & 26.72$^\dagger$ & 0.7824 & 0.1887 \\
\rowcolor{BrickRed!10}
D3IP (online)
 & 15.95 & 0.2857 & 0.6839
 & \underline{29.23} & \underline{0.8443} & \textbf{0.0790}
 & \underline{31.91} & \underline{0.9131} & \underline{0.0812}
 & \textbf{30.19} & \underline{0.8739} & \underline{0.0761} \\
\rowcolor{BrickRed!10}
D3IP (post-hoc)
 & 7.85 & 0.0124 & 1.2284
 & 21.33 & 0.6021 & 0.1670
 & \underline{32.06} & \underline{0.9162} & \underline{0.0769}
 & 28.33 & 0.8475 & \underline{0.0676} \\
\rowcolor{orange!10}
INO, 50 iters
 & 20.09 & 0.5783 & 0.2655
 & 20.21 & 0.5804 & 0.2683
 & 19.79 & 0.5576 & 0.2693
 & 19.10 & 0.5466 & 0.2830 \\
\rowcolor{orange!10}
INO, 100 iters
 & 22.48 & 0.6664 & 0.2139
 & 22.76 & 0.6706 & 0.2148
 & 22.07 & 0.6406 & 0.2294
 & 21.61 & 0.6349 & 0.2379 \\
\rowcolor{blue!10}
RAMP (PnP)
 & \textbf{27.77} & \textbf{0.8486} & \underline{0.0859}
 & \textbf{29.68} & \textbf{0.8656} & \underline{0.0845}
 & 29.28 & 0.8580 & 0.1235
 & \underline{30.11} & 0.8725 & 0.0899 \\
\rowcolor{blue!10}
RAMP (FLOWER)
 & 25.80 & 0.8144 & \textbf{0.0847}
 & 25.85 & 0.7951 & 0.1213
 & \textbf{32.08} & \textbf{0.9152} & \textbf{0.0799}
 & 29.89 & \textbf{0.8839} & \textbf{0.0674} \\
\midrule
\multicolumn{13}{l}{\emph{AFHQ-Dog prior $\rightarrow$ LSUN-Bedroom target}} \\
\midrule
\rowcolor{gray!10}
PnP-Flow (unaligned)
 & 23.08 & 0.7094 & 0.3195
 & 27.75 & \underline{0.8271} & 0.1845
 & 25.12 & 0.7423 & 0.3283
 & 29.04 & 0.8497 & 0.1656 \\
\rowcolor{gray!10}
FLOWER (unaligned)
 & 23.87 & 0.7656 & 0.2144
 & 22.50 & 0.7110 & 0.3056
 & \underline{29.79} & \underline{0.8915} & \underline{0.1417}
 & 28.27 & 0.8469 & 0.1425 \\
\rowcolor{BrickRed!10}
EM-Flow
 & 24.70 & \underline{0.7817} & 0.1862
 & 27.28$^\dagger$ & 0.8069 & 0.2142
 & 29.45$^\dagger$ & 0.8854 & 0.1715
 & 27.92$^\dagger$ & 0.8210 & 0.2007 \\
\rowcolor{BrickRed!10}
D3IP (online)
 & 12.99 & 0.2416 & 1.0579
 & \underline{28.50} & 0.8184 & \underline{0.1254}
 & 28.85 & 0.8671 & 0.1811
 & 30.41 & 0.8758 & 0.0906 \\
\rowcolor{BrickRed!10}
D3IP (post-hoc)
 & 12.57 & 0.2201 & 1.1358
 & \textsc{nan} & \textsc{nan} & \textsc{nan}
 & 28.25 & 0.8519 & 0.2190
 & 16.99 & 0.3532 & 0.7077 \\
\rowcolor{orange!10}
INO, 50 iters
 & 18.83 & 0.4816 & 0.5166
 & 18.91 & 0.4816 & 0.5179
 & 18.57 & 0.4551 & 0.5212
 & 17.96 & 0.4458 & 0.5393 \\
\rowcolor{orange!10}
INO, 100 iters
 & 20.77 & 0.5663 & 0.4440
 & 21.05 & 0.5685 & 0.4453
 & 20.34 & 0.5242 & 0.4647
 & 20.11 & 0.5295 & 0.4801 \\
\rowcolor{blue!10}
RAMP (PnP)
 & \underline{24.95} & \underline{0.7822} & \underline{0.1691}
 & \textbf{29.55} & \textbf{0.8660} & \textbf{0.1154}
 & 25.85 & 0.7720 & 0.2431
 & \textbf{31.16} & \textbf{0.8954} & \underline{0.0809} \\
\rowcolor{blue!10}
RAMP (FLOWER)
 & \textbf{25.21} & \textbf{0.8103} & \textbf{0.1262}
 & 26.56 & 0.7950 & 0.1490
 & \textbf{29.85} & \textbf{0.8930} & \textbf{0.1253}
 & \underline{30.62} & \underline{0.8785} & \textbf{0.0765} \\
\bottomrule
\end{tabular}
}
\end{table*}

\subsection{Experimental setup}
\label{sec:setup}

\paragraph{Types of mismatch.}
We consider several levels of mismatch.
The mildest one is an undertrained prior of the target dataset (CelebA~\citep{liu2015deep}$\rightarrow$CelebA), which has the right distribution but lacks fine detail.
Next, the content changes within the same kind of images (AFHQ-Dog~\citep{choi2020stargan}$\rightarrow$AFHQ-Cat), and then the whole scene (CelebA$\rightarrow$LSUN-Bedroom~\citep{yu2015lsun}, AFHQ-Dog$\rightarrow$LSUN-Bedroom).
The most severe mismatches are in medical imaging, where we start from a prior trained on chest CT slices of LoDoPaB-CT~\citep{leuschner2021lodopab}.
For sparse-view CT on the AAPM dataset~\citep{moen2021low}, the modality is the same, but the scans come from a different scanner and acquisition protocol and include abdominal slices, which the prior has not seen.
For knee MRI from fastMRI~\citep{zbontar2018fastmri}, both the anatomy and the modality change.

\paragraph{Inverse problems and data.}
We consider random inpainting ($85\%$ of the pixels missing, $90\%$ for Dog$\rightarrow$Cat), compressed sensing ($m/d=0.10$), Gaussian deblurring and phase retrieval on natural images, and MRI and sparse-view CT on medical images (App.~\ref*{app:inverse_problems}).
We align on measurements of 528 images per natural target, 226 MRI slices or 1246 CT slices. Each aligned prior is evaluated on a disjoint test set of 176 images per natural target (48 for CelebA), 96 knee slices and 112 CT slices.
RAMP and EM-Flow train LoRA adapters of rank 4 (32 for MRI) with Adam for 200 iterations, and the solvers use 25 to 100 steps. All experiments are run on two NVIDIA L40 GPUs (App.~\ref*{app:implementation}).

\paragraph{Baselines.}
\label{sec:baselines}
We compare RAMP against three families of methods.
The first keeps the weights fixed. It contains the \emph{unaligned} baselines PnP-Flow~\citep{martin2025pnp} and FLOWER~\citep{pourya2026flower}, two state-of-the-art flow-based solvers that use the mismatched prior directly, and INO~\citep{jia2026weak}, which is designed for mismatched priors.
The \emph{test-time} baseline is D3IP~\citep{chung2024deep}, which updates the weights online, on the test measurements, during sampling. It therefore uses more information during reconstruction than RAMP does, which makes the comparison less direct.
We also report a post-hoc run of D3IP, which reruns the sampler on the test set with its final updated weights~\citep[App.~E]{chung2024deep}.
The \emph{offline} baseline is EM-Flow, our implementation of the family of EM methods~\citep{bai2024expectation, bai2025learning, rozet2024learning} for a pretrained flow prior. It aligns the prior offline like RAMP, but refits it to its own reconstructions in image space.
All alignment methods share the same pretrained prior, LoRA adapters and solver (App.~\ref*{app:implementation}).
Checkpoints are selected on 16 held-out validation images, the only clean target images that we use. Selecting the checkpoints by the measurement residual instead, which needs no clean images, changes PSNR by at most $0.11$\,dB for RAMP and $0.26$\,dB for EM-Flow (App.~\ref*{app:implementation}). This is negligible compared to the gains of RAMP.

\begin{figure*}[t]
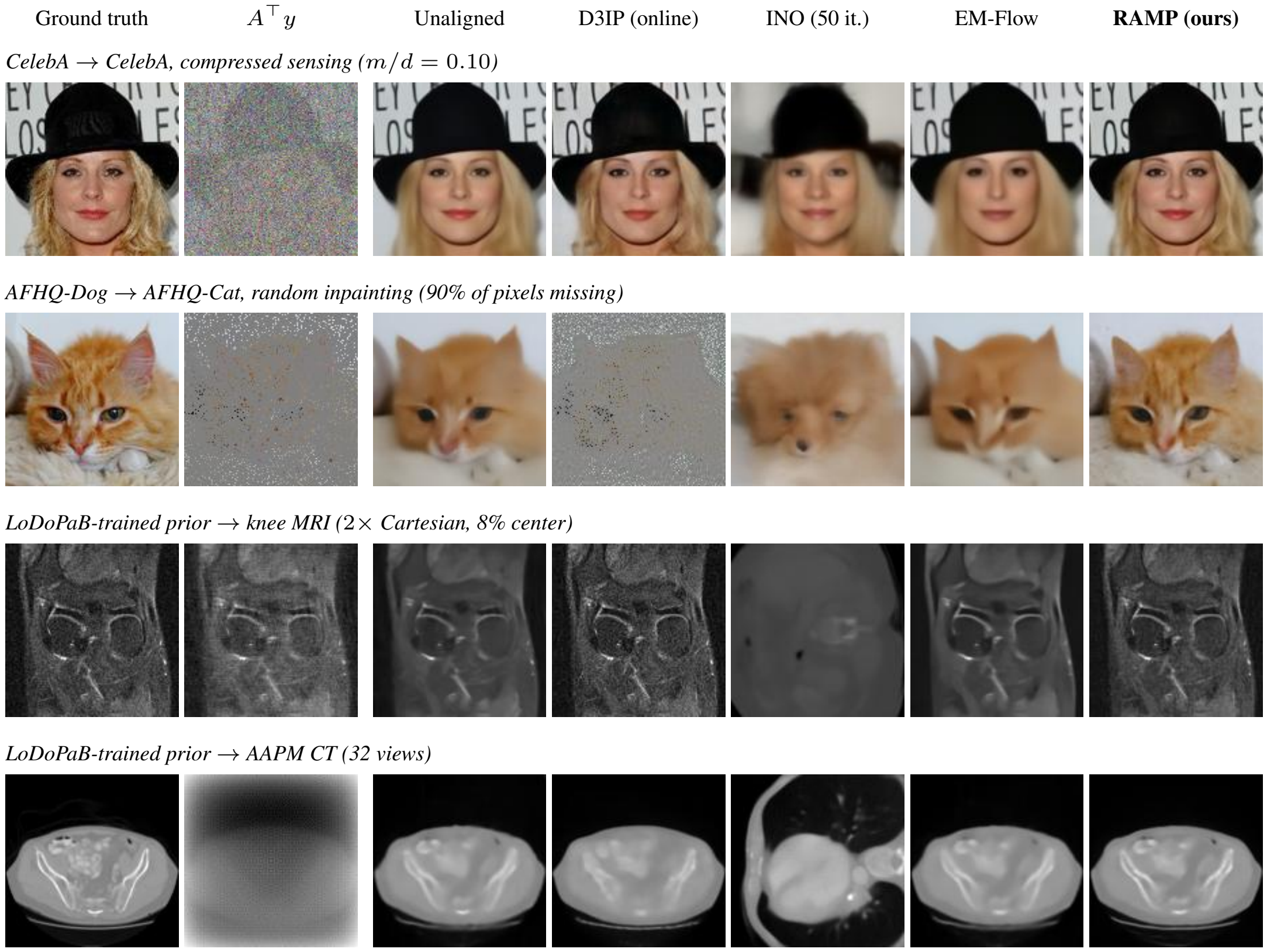

\centering
\renewcommand{\QualW}{0.112\textwidth}%
\setlength{\tabcolsep}{1pt}
\renewcommand{\arraystretch}{1}
\begin{tabular}{c@{\hspace{2pt}}c@{\hspace{5pt}}ccccc}
\QualHead{Unaligned}
\QualProb{CelebA $\rightarrow$ CelebA, compressed sensing ($m/d=0.10$)}
\QualRows{face2face_CS}{pnp}{ramp_pnp}{0002}
\QualProb{AFHQ-Dog $\rightarrow$ AFHQ-Cat, random inpainting (90\% of pixels missing)}
\QualRows{dog2cat_RI}{pnp}{ramp_pnp}{0008}
\QualProb{LoDoPaB-trained prior $\rightarrow$ knee MRI ($2\times$ Cartesian, 8\% center)}
\QualRows{mri_knee}{pnp}{ramp}{0002}
\QualProb{LoDoPaB-trained prior $\rightarrow$ AAPM CT (32 views)}
\QualRows{ct_lodopab}{pnp}{ramp}{0005}
\end{tabular}
\vspace{-6pt}
\caption{Qualitative comparison on natural and medical images (prior $\rightarrow$ target). Left to right: ground truth, $A^\top y$, and reconstructions from the unaligned solver (PnP-Flow for natural images, FLOWER for MRI and CT), online D3IP, INO~\citep{jia2026weak} (50 iterations), EM-Flow, and RAMP.}
\label{fig:qual_main}
\end{figure*}

\subsection{Main results}
\label{sec:natural}
\label{sec:medical}

Tables~\ref{tab:natural_large} and~\ref{tab:medical_large} show that RAMP improves the unaligned solver for all four prior$\rightarrow$target combinations, all inverse problems and both solvers (examples in Figure~\ref{fig:qual_main}).
The gain is larger for the weaker of the two solvers in every setting, where there is more to recover.
RAMP has the best PSNR in 15 of the 16 natural-image settings (four prior$\rightarrow$target combinations times four inverse problems) and on CT.

Among the baselines, D3IP is the strongest where it works. It is $0.08$\,dB ahead of RAMP on CelebA$\rightarrow$CelebA phase retrieval and $1.3$\,dB ahead on knee MRI, at $23$--$115$\,s per test image.
On inpainting, however, it is about $10$\,dB below the unaligned solver, and no setting in our sweep improved on the unaligned solver for this problem (App.~\ref*{app:implementation}). Rerunning the solver with its updated weights also degrades the reconstruction or diverges on most tasks, so its correction cannot be reused.
EM-Flow improves on the unaligned solver in only 3 of the 16 natural-image settings and gains at most $0.5$\,dB on MRI and CT, since its targets are its own reconstructions, and INO stays below the best unaligned solver.

\paragraph{Effect of the forward model.}
The improvement depends strongly on the forward model.
Over the best unaligned solver, RAMP gains $0.7$--$2.5$\,dB on random inpainting, compressed sensing and phase retrieval, and $0.06$--$0.55$\,dB on Gaussian deblurring.
As Section~\ref{sec:mechanism} suggests, the first three forward models keep some information about all the content of the image, so the measurements constrain all directions of the adapter.
The blur observes every pixel, but removes the high frequencies, where the priors differ most (App.~\ref*{app:additional}).

\begin{figure*}[t]
\centering
\includegraphics[width=\textwidth]{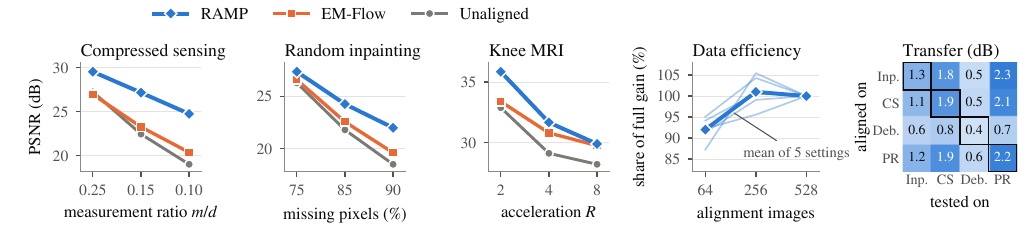}
\vspace{-6pt}
\caption{Left: PSNR as the problem becomes more ill-posed (CelebA$\rightarrow$Bedroom and knee MRI, FLOWER). \emph{Data efficiency}: share of the full gain (528 images) reached with 64 and 256 images (thin: five prior$\rightarrow$target and problem combinations; thick: mean). \emph{Transfer}: PSNR gain of priors aligned on one problem (rows) and tested on another (columns), averaged over the four prior$\rightarrow$target combinations.}
\label{fig:analysis_main}
\end{figure*}

\begin{table}[t]
\centering
\caption{Quantitative results on medical images with the LoDoPaB-trained prior. All methods except INO use the FLOWER solver. \textbf{Best}, \underline{second-best}.}
\label{tab:medical_large}
\setlength{\tabcolsep}{2.5pt}
\resizebox{\columnwidth}{!}{%
\begin{tabular}{lccc@{\hskip 6pt}ccc}
\toprule
\rowcolor{white}
\multicolumn{1}{l}{Method / Task}
& \multicolumn{3}{c}{\thead{Knee MRI ($R{=}2$)}}
& \multicolumn{3}{c}{\thead{AAPM CT (32 views)}} \\
\cmidrule(lr){2-4}\cmidrule(lr){5-7}
\rowcolor{white}
& PSNR$\uparrow$ & SSIM$\uparrow$ & LPIPS$\downarrow$
& PSNR$\uparrow$ & SSIM$\uparrow$ & LPIPS$\downarrow$ \\
\midrule
\rowcolor{gray!10}
FLOWER (unaligned)
 & 32.88 & 0.7859 & 0.1931
 & 37.89 & 0.8998 & \underline{0.0500} \\
\rowcolor{BrickRed!10}
EM-Flow
 & 33.39 & 0.7893 & 0.2153
 & \underline{38.27} & \underline{0.9292} & 0.0510 \\
\rowcolor{BrickRed!10}
D3IP (online)
 & \textbf{37.13} & \textbf{0.9032} & \textbf{0.0156}
 & 37.40 & 0.9257 & 0.0548 \\
\rowcolor{BrickRed!10}
D3IP (post-hoc)
 & 26.24 & 0.6102 & 0.1577
 & 37.39 & 0.9255 & 0.0565 \\
\rowcolor{orange!10}
INO, 50 iters
 & 22.10 & 0.4732 & 0.3386
 & 21.39 & 0.3996 & 0.2396 \\
\rowcolor{orange!10}
INO, 100 iters
 & 23.29 & 0.4989 & 0.3267
 & 24.35 & 0.4992 & 0.2110 \\
\rowcolor{blue!10}
RAMP (ours)
 & \underline{35.86} & \underline{0.8757} & \underline{0.0674}
 & \textbf{39.86} & \textbf{0.9479} & \textbf{0.0290} \\
\bottomrule
\end{tabular}
}
\end{table}

\paragraph{Effect of the mismatch.}
The improvement also depends on the mismatch. For inpainting, where the forward model is the same, the gain grows from $0.7$\,dB with the undertrained prior to $1.3$--$1.8$\,dB when the prior comes from a different dataset.
The medical results are consistent with this trend, although the forward models also differ. RAMP gains $2.0$\,dB on CT and $3.0$\,dB on knee MRI, the most severe mismatch.
The undertrained prior mainly lacks fine detail, whereas a prior from a different dataset misses content that the measurements carry. EM-Flow also improves on inpainting only when the prior comes from a different dataset.

\paragraph{Efficiency.}
With 64 alignment images, RAMP reaches $87$--$95\%$ of its full gain (Figure~\ref{fig:analysis_main}).
The alignment is a one-time cost of $42$\,min to $3.6$\,h on one L40 GPU (App.~\ref*{app:complexity}).

\subsection{Ill-posedness}
\label{sec:illposed}

When the number of measurements varies (Figure~\ref{fig:analysis_main}, left), RAMP remains better than the unaligned solver and EM-Flow at every level.
For compressed sensing and random inpainting, its gain over the unaligned solver grows as measurements are removed (from $2.3$ to $5.8$\,dB and from $1.1$ to $3.5$\,dB).
With fewer measurements the reconstruction relies more on the prior, so a better prior matters more.
EM-Flow stays close to the unaligned solver, as it refits the prior to its own reconstructions.
For MRI the gain of RAMP decreases with the acceleration (from $3.0$ to $1.7$\,dB), which we attribute to the frequencies that Cartesian undersampling removes entirely, as the blur does.

\begin{figure}[t]
\centering
\includegraphics[width=\columnwidth]{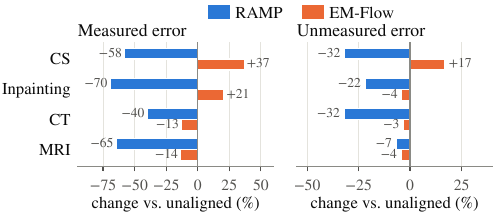}
\vspace{-6pt}
\caption{Change of the measured and unmeasured test error over the unaligned solver (lower is better). CS and inpainting use PnP-Flow and four prior$\rightarrow$target combinations (App.~\ref*{app:additional}).}
\label{fig:nullspace_main}
\end{figure}

\subsection{Transfer across forward models}
\label{sec:transfer}

A prior aligned on one inverse problem also improves the other three problems for the same prior and target. This holds for all 16 RAMP priors (Figure~\ref{fig:analysis_main}, right), and in 13 of 16 cases a prior aligned on another problem is at least as good as the one aligned on the test problem itself.
RAMP thus generalizes to forward models not used for alignment, as expected from a correction of the prior.

\subsection{Null-space recovery}
\label{sec:ablations}

We split the test error into its measured and null-space parts (Figure~\ref{fig:nullspace_main}).
RAMP removes about a third of the unmeasured error for compressed sensing and CT and a fifth for random inpainting, while EM-Flow removes at most $4\%$.
Because the adapter weights are shared, the update that fits the measured part of the prediction also changes the unmeasured part, and in our experiments this change points toward the target when the measurements cover the image (Sections~\ref{sec:mechanism} and~\ref{sec:gaussian_poc}).
On MRI, most of the error and gain is measured.

\section{Discussion}
\label{sec:discussion}

\paragraph{Conclusion.}
We introduced RAMP, an algorithm that realigns a mismatched flow prior using only a limited number of degraded measurements from the target distribution. By aligning one-step flow predictions in measurement space, RAMP produces a reusable prior that improves downstream inverse problem reconstruction without test-time fine-tuning. We evaluated RAMP on a range of inverse problems and distributional mismatches, and showed its consistent gains over comparable methods.

\paragraph{Limitations.}
The realignment is bottlenecked by the number of available measurements, the severity of the mismatch, and the ill-posedness of the inverse problem. RAMP does not always match test-time adaptation, and on knee MRI D3IP gives a higher PSNR. The null space is recovered only partially, and whether more of it can be recovered remains open. The gains are small under Gaussian deblurring, and our results come from single runs.

\paragraph{Future work.}
We plan to provide further theoretical guarantees for the realignment and to scale to 3D images and text-guided reconstruction.

\FloatBarrier

\section*{Acknowledgements}

We thank Professor Yuejie Chi of Yale University for providing guidance on this paper.
The work of Timofey Efimov is in part supported by the National Science Foundation Graduate Research Fellowship under DGE2140739.

\section*{LLM Usage Statement}

The authors take full responsibility for all submitted content, regardless of any LLM or AI-tool use.
The authors used Claude, mainly Opus 5.5, for designing the larger-scale experiments.
The core code for the methods was written by the authors, and Claude agents were then actively used for many of the experiments.
Additionally, Claude was used in writing, specifically for editing and improving the text and sometimes rewriting paragraphs.
ChatGPT was used to generate the figures from sketches provided by the authors, and to help with the derivations in the proofs.

\clearpage
\appendix
\renewcommand{\topfraction}{0.92}\renewcommand{\bottomfraction}{0.8}\renewcommand{\textfraction}{0.06}
\renewcommand{\floatpagefraction}{0.5}\renewcommand{\dbltopfraction}{0.92}\renewcommand{\dblfloatpagefraction}{0.8}
\setcounter{topnumber}{4}\setcounter{bottomnumber}{3}\setcounter{totalnumber}{7}\setcounter{dbltopnumber}{3}
\makeatletter
\setlength{\@fptop}{0pt}\setlength{\@fpsep}{14pt plus 2pt}\setlength{\@fpbot}{0pt plus 1fil}
\setlength{\@dblfptop}{0pt}\setlength{\@dblfpsep}{14pt plus 2pt}\setlength{\@dblfpbot}{0pt plus 1fil}
\makeatother
\appendix

\section{Analysis of RAMP}
\label{app:analysis}
\label{app:theory}

This section contains the derivations for Sections~\ref{subsec:objective} and~\ref{sec:mechanism}.
We consider a linear forward model throughout.

\subsection{Notation and setting}
\label{app:notation}

Let $A\in\mathbb{R}^{m\times d}$ be a linear forward model and let
\[
P=A^\dagger A,\qquad Q=I-P
\]
be the orthogonal projectors onto $\operatorname{range}(A^\top)$ and $\ker(A)$, so that $x=Px+Qx$ and $Ax=APx$.
For complex-valued forward models, the transpose is replaced by the adjoint.

In each iteration of Algorithm~\ref{alg:ramp} the reconstruction $\tilde{x}$ is fixed and renoised as $z=t\tilde{x}+(1-t)\varepsilon$ with $\varepsilon\sim p_0$, at levels $t<1$ of the solver schedule.
We write
\[
D_\theta(z,t)=z+(1-t)f_\theta(z,t),\qquad w(t)=(1-t)^{-2}.
\]
Expectations in the alignment loss are over the measurements, the reconstructions, the renoising levels and the renoising noise.
The target denoiser is $D_\star(z,t)=\mathbb{E}_\star[x_1\mid tx_1+(1-t)\varepsilon=z,t]$ with $x_1\sim p_\star$.
Its inputs are renoised target images, whereas the inputs of the alignment loss are renoised reconstructions, and the two distributions differ while the prior is mismatched.

\subsection{The alignment loss as measured flow matching}
\label{app:identity}

By the definition of $D_\theta$,
\begin{align*}
AD_\theta(z,t)-y
&=Az+(1-t)Af_\theta(z,t)-y\\
&=(1-t)\left(Af_\theta(z,t)-\frac{y-Az}{1-t}\right).
\end{align*}
Dividing the squared norm by $(1-t)^2$ gives~\eqref{eq:projected_fm}.
Since $z=t\tilde{x}+(1-t)\varepsilon$, the regression target is
\begin{equation}
\frac{y-Az}{1-t}
=A(\tilde{x}-\varepsilon)+\frac{y-A\tilde{x}}{1-t}.
\label{eq:fm_consistency_term}
\end{equation}
If the reconstruction is consistent, $A\tilde{x}=y$, the second term vanishes and
\[
\frac{\|AD_\theta-y\|^2}{(1-t)^2}
=\|A(f_\theta-(\tilde{x}-\varepsilon))\|^2.
\]
Here $\tilde{x}-\varepsilon$ is the velocity of the straight path from $\varepsilon$ to $\tilde{x}$, so the alignment loss is the flow-matching loss on the measured part of the velocity.
The network still predicts the unconditional velocity from $(z,t)$, and $y$ enters only through the target.
If $A\tilde{x}\ne y$, the term $(y-A\tilde{x})/(1-t)$ of~\eqref{eq:fm_consistency_term} remains in the target.
The loss measures the error in the norm $\|Av\|^2=v^\top A^\top Av$, which equals $\|Pv\|^2$ when $AA^\top=I_m$.

\subsection{The measured regression target}
\label{app:unbiased}

\paragraph{Proof of Proposition~\ref{prop:unbiased}.}
Fix $t<1$.
Since $\eta$ is independent of $x_1$ and of the renoising noise,
\[
\mathbb{E}[y\mid z,t]
=A\,\mathbb{E}[x_1\mid z,t]
=AD_\star(z,t).
\]
We write
\[
AD_\theta-y=A(D_\theta-D_\star)+(AD_\star-y).
\]
The first term is a function of $(z,t)$ and the second has zero conditional mean given $(z,t)$, so their inner product has zero expectation and
\begin{align*}
\mathbb{E}\|AD_\theta-y\|^2
&=\mathbb{E}\|A(D_\theta-D_\star)\|^2+C(t),\\
C(t)&=\mathbb{E}\|AD_\star-y\|^2.
\end{align*}
The constant $C(t)$ does not depend on $\theta$, and averaging over $t$ with the weights $w(t)$ gives the claim. \hfill$\square$

The measurements may be noisy: the regression target is $\mathbb{E}[y\mid z,t]$, and $C(t)$ is the variance of $y$ that remains given $z$.
If the model cannot represent $AD_\star$, the minimizer is its best approximation in the norm induced by $A$.

\paragraph{Fixed point at the target prior.}
Assume that $y$ is the measurement of a target image, with marginal density $p_\star^Y$, and that the solver samples $\tilde{x}\sim p_\star(x\mid y)$.
Then
\[
p_\star^Y(y)\,p_\star(\tilde{x}\mid y)
=p_\star(\tilde{x})\,p(y\mid\tilde{x}),
\]
so $(\tilde{x},y)$ has the joint law of a target image and its measurement.
Proposition~\ref{prop:unbiased} then applies with $x_1$ replaced by $\tilde{x}$, and the target denoiser minimizes the alignment loss.
The target prior is therefore a fixed point of the population objective.
The argument needs posterior samples: with posterior means, $\tilde{x}$ does not follow $p_\star$.
We do not prove that the iterations of RAMP converge to this fixed point.

\paragraph{Mismatched prior.}
While the prior is mismatched, $(z,y)$ follows the joint law induced by the current solver, and $\mathbb{E}[y\mid z,t]$ differs from $AD_\star(z,t)$ in general.
The target of the loss is still the measurement, so the null-space content of the reconstruction is never used as a target, but the reconstruction determines the inputs $z$.

\subsection{How the measurement residual changes the null-space part of the prediction}
\label{app:transfer}

Let $\phi\in\mathbb{R}^{d_\phi}$ be the adapter parameters and $\delta$ an update.
For a fixed input $(z,t)$ and a reference adapter $\bar\phi$ with $\bar D=D_{\theta(\bar\phi)}$,
\[
D_{\theta(\bar\phi+\delta)}(z,t)
=\bar D(z,t)+J(z,t)\delta+o(\|\delta\|),
\]
where $J(z,t)\in\mathbb{R}^{d\times d_\phi}$ is the Jacobian $\partial D_{\theta(\phi)}(z,t)/\partial\phi$ at $\bar\phi$.
With the residual $r_y=y-A\bar D(z,t)$ of Figure~\ref{fig:ramp_coupling}, a gradient step with learning rate $\tau$ on the loss~\eqref{eq:empirical_objective} is
\begin{equation}
\delta=2\tau\,\mathbb{E}[w(t)J(z,t)^\top A^\top r_y].
\label{eq:adapter_gradient}
\end{equation}
To first order, it changes the null-space part of the prediction at another input $(z',t')$ by
\begin{equation}
\begin{split}
Q\Delta D(z',t')\approx{}&2\tau\,\mathbb{E}\big[w(t)QJ(z',t')\\
&\hspace{17mm}\cdot J(z,t)^\top A^\top r_y\big],
\end{split}
\label{eq:cross_kernel}
\end{equation}
where the expectation is over the alignment inputs and their measurements.
The update~\eqref{eq:adapter_gradient} averages the residuals of all alignment measurements and renoising levels, so the adapter parameters are constrained by all of them together.
Since $QA^\top=0$, the residual has no direct effect on the null space.
The change comes through the matrix $QJ(z',t')J(z,t)^\top A^\top$, which is nonzero when the parameters that change the measured part of the prediction also change its null-space part (Figure~\ref{fig:ramp_coupling}).
Whether this change points toward the target depends on the model and the data, and we study it empirically in Sections~\ref{sec:gaussian_poc} and~\ref{sec:ablations}.

\label{app:conditions}

\paragraph{Nonlinear forward models.}
For a nonlinear forward model $\mathcal A$, in general $\mathbb{E}[\mathcal A(x_1)\mid z,t]\ne\mathcal A(D_\star(z,t))$, so Proposition~\ref{prop:unbiased} does not cover phase retrieval, which we study empirically.
The local description~\eqref{eq:cross_kernel} still applies with the Jacobian of $\mathcal A$ at the current prediction in place of $A$.

\section{A Controlled Gaussian Experiment}
\label{app:gaussian}

We test the coupling of Section~\ref{sec:mechanism} in a model where the target prior, the denoiser and the posterior are known in closed form.
The goal is to see whether parameters that control both the measured and the unmeasured part of the image can recover at least part of the null space and improve the reconstruction for ill-posed forward models.

\paragraph{Setup.}
Images are $32\times32$ and the prior is Gaussian with five parameters: two set the texture through the power spectrum of a stationary covariance, and three set the mean, a combination of a constant, a linear ramp and a blob in the center.
The prior and the target differ in the texture, the mean, or both.
We measure $256$ target images once through one of six forward models with orthonormal rows: random inpainting, compressed sensing, a low-pass filter, Fourier lines, inpainting with an unobserved central block, and $4\times$ super-resolution.
Each forward model measures about $6\%$ of the image, and we run three seeds per forward model.
The five parameters take the role of the adapter, the denoiser is the posterior mean under the Gaussian prior, and the reconstruction step samples the exact posterior under the current parameters.
We compare RAMP with the image-space refit of EM-Flow and report the share of the posterior mismatch removed, measured by the KL divergence between the posteriors of the target prior and of the aligned prior.

\begin{figure}[!htbp]
\centering
\includegraphics[width=\columnwidth]{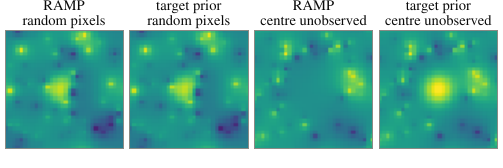}
\caption{Gaussian model, target with a central blob: reconstructions with the RAMP prior and with the target prior. RAMP recovers the blob from random pixels, but not when the center is unobserved.}
\label{fig:gaussian_visuals}
\end{figure}

\paragraph{Results.}
For a texture mismatch (Figure~\ref{fig:gaussian_rate}, median over the forward models), RAMP removes $99\%$ of the mismatch after three rounds and $99.8\%$ after six, and its null-space reconstructions match those of the target prior.
The image-space refit removes $30\%$ after six rounds and $99\%$ after about 25, since its targets in the null space carry the texture of the current prior.
A texture parameter changes the whole image, so fitting its measured part determines its null-space part as well.
When the blob lies in a central block that the forward model never observes, neither method learns it, while both learn it from the other forward models (Figure~\ref{fig:gaussian_visuals}).
The experiment confirms that parameters which couple many pixels of the image help to recover the null space, provided that the forward model covers the image sufficiently.
When the center of the image is not observed, it is not recovered, so the null-space recovery depends on the mismatch, the forward model and the parameterization.
RAMP still reaches the correct posterior significantly faster than EM-Flow.

\section{Extended Related Work}
\label{app:related}

When clean target-domain data are scarce, existing work either uses the mismatched prior as is, adapts it at test time on the measurements being reconstructed, or learns a new prior from corrupted data.

\paragraph{Using a mismatched prior as is.}
A body of work characterizes the failure modes of mismatched priors, such as hallucination, instability, and the accuracy--stability tradeoff~\citep{gottschling2025troublesome, renaud2024plug, guan2024solving}.
Recently,~\citet{jia2026weak} showed that weak or mismatched diffusion priors can perform nearly as well as in-domain ones when the measurements are highly informative, but fail when they are not.
These training-free approaches leave the prior unchanged, while we target the strongly undersampled regime, where the reconstruction relies mostly on the prior.
We therefore include the method of~\citet{jia2026weak} as a baseline.

\paragraph{Adapting at test time.}
Deep-image-prior methods such as SCD and D3IP~\citep{barbano2025steerable, chung2024deep}, as well as patch-based test-time adaptation~\citep{hu2025test}, update the weights of the model while reconstructing each evaluated image.
At every level of the solver, D3IP takes gradient steps on the measurement residual of the denoised prediction and continues the trajectory under the updated model.
The updates are made for the images being reconstructed, and its authors report that rerunning the sampler with the final weights degrades the reconstruction~\citep[App.~E]{chung2024deep}.
From this family we compare with D3IP only. It generally outperforms SCD~\citep{chung2024deep}, which it extends with a batch of samples in each update. Patch-based test-time adaptation uses the same procedure with a patch-based prior, which is orthogonal to our work.
In contrast to the test-time adaptation methods, RAMP aligns the prior once, offline, on measurements disjoint from the test set, and the aligned prior is reused without test-time updates.

\paragraph{Learning a prior from corrupted data.}
Ambient-diffusion methods~\citep{daras2023ambient} and GSURE-based training~\citep{kawar2023gsure} learn a clean distribution directly from corrupted observations, and ambient posterior sampling~\citep{aali2025ambient} uses such priors for inverse-problem solving.
GSURE-based training takes the back-projected measurements, with added noise, as the inputs of the network, and supervises its output only in the range of the forward model.
It assumes a different forward model for each measurement, such that together they cover the whole image.
Its experiments remove $20$ to $60\%$ of the patches of CelebA images or use an acceleration of $R=4$ on knee MRI, with about $163$k and $25$k training measurements.
In our setting there is a single forward model, and at our levels of ill-posedness the back-projected measurements contain little of the image (column $A^\top y$ in Figures~\ref{fig:qual_face2bed}--\ref{fig:qual_zoom_medical_full}), so they are poor inputs for aligning a prior.
Expectation--maximization (EM) methods~\citep{bai2024expectation, bai2025learning, rozet2024learning} alternate between reconstructing each measurement under the current model and refitting the model to these reconstructions.
When the forward model is highly ill-posed, most of each reconstruction lies in the null space of $A$ and comes from the current prior, so the model is refit to its own completions.
These methods start from a Gaussian prior~\citep{rozet2024learning} or from a model trained on 50 clean images~\citep{bai2024expectation, bai2025learning}, and use on the order of 25k (MRI) to 50k (CIFAR-10) measurements, typically with a different forward model for each measurement.
With a single ill-posed forward model and a few hundred measurements, the target distribution cannot be identified from the data, since the null space of $A$ is never observed.
RAMP instead starts from a pretrained prior of a related domain, which supplies the structure that the measurements cannot determine, and aligns it with a few hundred to about a thousand measurements (Section~\ref{sec:mechanism}).
As a baseline, we also construct EM-Flow, a flow-matching version of EM that refits the prior to its own reconstructions (Section~\ref{sec:baselines}).

\section{Flow-Based Solvers for Inverse Problems}
\label{app:solvers}

We describe the two solvers of Section~\ref{subsec:solvers} in the notation of the solver step~\eqref{eq:solver_step}.
Both form the denoised prediction $\hat{x}_1=D_\theta(x_{t_n},t_n)$ and renoise to the next level with $\mathcal{R}_{t_{n+1}}$. They differ in the data-consistency step $\mathit{DC}_y$.

\paragraph{PnP-Flow~\citep{martin2025pnp}.}
PnP-Flow is a plug-and-play forward-backward splitting scheme with the data-fidelity term $F(x)=\tfrac{1}{2}\|Ax-y\|_2^2$.
Its data-consistency step is a gradient step on $F$:
\begin{equation}
\mathit{DC}_y(\hat{x}_1)=\hat{x}_1-\gamma_{n+1}\,A^\top(A\hat{x}_1-y).
\label{eq:pnpflow_grad}
\end{equation}
Here $\gamma_{n+1}$ is the step size of the level $t_{n+1}$ to which the result is renoised. The step size is $\gamma_n=(1-t_n)^\alpha$ with $\alpha\in(0,1]$, so the data-consistency step vanishes as $t_n\to1$.

\paragraph{FLOWER~\citep{pourya2026flower}.}
FLOWER constructs each step as an approximate sample from the posterior of $x_1$ given $y$.
It approximates $p(x_1\mid x_{t_n})$ by an isotropic Gaussian centered at the denoised prediction,
\begin{equation}
\tilde{p}(x_1\mid x_{t_n})=\mathcal{N}\!\left(\hat{x}_1,\,\nu_{t_n}^2 I\right),
\qquad
\nu_t=\frac{1-t}{\sqrt{t^2+(1-t)^2}},
\label{eq:flower_prior}
\end{equation}
following $\Pi$GDM~\citep{song2023pseudoinverse}.
With the Gaussian likelihood $p(y\mid x_1)=\mathcal{N}(Ax_1,\sigma^2I)$, the approximate posterior of $x_1$ given $x_{t_n}$ and $y$ is Gaussian, and its mean is the data-consistency step:
\begin{equation}
\mathit{DC}_y(\hat{x}_1)
=\left(\nu_{t_n}^{-2}I+\sigma^{-2}A^\top A\right)^{-1}\!\left(\nu_{t_n}^{-2}\,\hat{x}_1+\sigma^{-2}A^\top y\right).
\label{eq:flower_mu}
\end{equation}
Equivalently, $\mathit{DC}_y(\hat{x}_1)$ minimizes $\tfrac12\|Ax-y\|_2^2+\tfrac{\mu^{\mathrm{F}}_n}{2}\|x-\hat{x}_1\|_2^2$ over $x$, with the proximal weight $\mu^{\mathrm{F}}_n=\sigma^2/\nu_{t_n}^2$.

\paragraph{Settings in this paper.}
For PnP-Flow we use $\alpha=1$ and the larger step size $\gamma_n=c\,(1-t_n)$ with $c>1$.
For FLOWER on MRI, phase retrieval and Dog$\rightarrow$Bedroom deblurring we replace $\mu^{\mathrm{F}}_n$ by the weight $\mu_n=\mu_1\,(n/(N-1))^2$, which is larger over most of the schedule.
We increase $c$ and $\mu_1$ over the original settings, since a mismatched prior requires more weight on the data-consistency step, and this gives better reconstructions.
The values are given in App.~\ref{app:implementation}, and all other settings of the solvers are unchanged.

\section{Computational Complexity}
\label{app:complexity}

Let $N$ be the number of solver steps, $K$ the number of renoising levels per RAMP update, $n_{\mathrm{avg}}$ the number of denoiser calls averaged per solver step ($n_{\mathrm{avg}} = 5$ in our experiments), $C_f$ the cost of one denoiser forward pass and $C_b$ the cost of one backward pass.

\paragraph{D3IP.}
At each of the $N$ steps, D3IP takes $K_{\mathrm{opt}}$ weight updates on the batch being reconstructed (one forward and one backward pass each) before its prediction, so reconstructing one batch costs
\begin{equation*}
  C_{\mathrm{D3IP}} = N\bigl[K_{\mathrm{opt}}(C_f + C_b) + n_{\mathrm{avg}}\,C_f\bigr],
\end{equation*}
with $NK_{\mathrm{opt}}$ gradient updates; we use $K_{\mathrm{opt}} = 50$. This cost is paid again for every batch that is reconstructed.

\paragraph{RAMP.}
One outer iteration runs the $N$-step solver without gradients, evaluates the alignment loss at $K$ renoising levels, and updates the adapter:
\begin{equation*}
  C_{\mathrm{RAMP}} = N n_{\mathrm{avg}}\,C_f + K(C_f + C_b)
\end{equation*}
per alignment batch and iteration. We use $K = N$ renoising levels of the solver schedule; Table~\ref{tab:ablations_levels} uses fewer. Alignment runs once, offline, for $I = 200$ iterations; afterwards every reconstruction costs only the $N n_{\mathrm{avg}}\,C_f$ of the solver, with no weight updates.

\paragraph{EM-Flow.} The cost per iteration is the same as for RAMP.

\paragraph{Measured wall-clock time.}
Table~\ref{tab:wallclock} reports the times measured in our runs for one natural-image setting and for the two medical settings.
The alignment of RAMP is a one-time cost of $42$\,min to $3.6$\,h, which can be reduced by using fewer renoising levels (Table~\ref{tab:ablations_levels}), and EM-Flow costs about the same.
After alignment, reconstruction costs the same as with the unaligned solver ($0.5$--$5$\,s per image).
D3IP takes $23$--$115$\,s for every test image, i.e., roughly $20$ to $50$ times the solver, so the one-time cost of RAMP is recovered after about $60$--$120$ test images.
INO at 50 iterations takes about $1.5$\,s per image.

\paragraph{Scaling with the number of images.}
The cost of D3IP grows with the number of reconstructed images, since it adapts on each of them.
RAMP aligns once on a small set of measurements and then reconstructs new measurements at the cost of the solver.
So as the dataset grows, RAMP becomes much more efficient than D3IP.

\begin{table}[t]
\centering
\caption{Wall-clock time on one NVIDIA L40 GPU: alignment for all 200 iterations, the other rows per test image.}
\label{tab:wallclock}
\centering
\setlength{\tabcolsep}{3pt}
\resizebox{\columnwidth}{!}{%
\begin{tabular}{lccc}
\toprule
 & CelebA$\rightarrow$Bedroom, & Knee MRI & AAPM CT \\
 & deblurring (25 steps) & (100 steps) & (25 steps) \\
\midrule
\multicolumn{4}{l}{\emph{One-time alignment (200 iterations)}} \\
RAMP & 42\,min & 214\,min & 51\,min \\
EM-Flow & 45\,min & 198\,min & 51\,min \\
\midrule
\multicolumn{4}{l}{\emph{Reconstruction, per test image}} \\
Unaligned / RAMP / EM-Flow & 0.45\,s & 5.1\,s & 1.3\,s \\
D3IP (online) & 23\,s & 115\,s & 45--54\,s \\
INO (50 iterations) & 1.5\,s & 1.4\,s & 1.5\,s \\
\bottomrule
\end{tabular}
}
\end{table}

\section{Inverse Problems Details}
\label{app:inverse_problems}

For an image $x \in \mathbb{R}^{C \times H \times W}$ with $d = CHW$, we use the following forward models.
In the main experiments, $85\%$ of the pixels are missing for inpainting ($90\%$ for Dog$\rightarrow$Cat), $m/d=0.10$ for compressed sensing, $\sigma_{\mathrm{blur}}=1.5$ for deblurring ($2.0$ for Dog$\rightarrow$Bedroom), $R=2$ with the central $8\%$ of the lines fully sampled for MRI, and 32 views for CT; App.~\ref{app:illposedness} varies these levels.
The measurement noise is additive Gaussian with standard deviation $\sigma$, see~\eqref{eq:gauss_forward}.
For natural images we use $\sigma = 0.01$.
For MRI and CT the noise is scaled by the standard deviation of the clean measurements, $\sigma = 0.01 \cdot \mathrm{std}(y)$, which keeps the signal-to-noise ratio comparable across measurements of different magnitudes.

\paragraph{Random inpainting.}
The image is multiplied pixel-wise by a binary mask whose entries are drawn i.i.d.\ and are zero with a probability equal to the share of missing pixels.

\paragraph{Gaussian deblurring.}
The image is convolved with an isotropic Gaussian kernel of standard deviation $\sigma_{\mathrm{blur}}$ and support $9\times9$, applied per channel via the FFT with circular padding.

\paragraph{Compressed sensing.}
The image is vectorized and multiplied by $A \in \mathbb{R}^{m \times d}$ with $A_{ij} \overset{\text{i.i.d.}}{\sim} \mathcal{N}(0, 1/m)$, where $m/d$ is the measurement ratio.
The matrix is sampled once and shared across test images.

\paragraph{Phase retrieval.}
We use coded-diffraction measurements $y = |\mathcal{F}(\Phi_j x)|$, $j=1,2$, with two random phase masks $\Phi_1, \Phi_2$ and $2\times$ oversampling of the Fourier transform $\mathcal{F}$.

\paragraph{Single-coil MRI.}
We use 1D Cartesian undersampling in $k$-space at acceleration $R$, with the central lines fully sampled, on $128\times128$ knee slices from fastMRI.

\paragraph{Sparse-view CT.}
We use the parallel-beam Radon transform at projection angles uniformly spaced in $[0, \pi)$, on $128 \times 128$ slices from the AAPM low-dose CT dataset~\citep{moen2021low}.

\section{Implementation Details}
\label{app:implementation}

\paragraph{Data and priors.}
The natural-image priors are trained with the code of~\citet{martin2025pnp} on CelebA and AFHQ-Dog, and the medical prior with the same code on the 35{,}820 training slices of LoDoPaB-CT~\citep{leuschner2021lodopab}, resized to $128\times128$.
For each natural target we align on 528 images and test on 176 other images (48 for CelebA).
For knee MRI we use 226 fastMRI slices~\citep{zbontar2018fastmri} for alignment and 96 other slices for testing.
For CT we use 1246 AAPM slices~\citep{moen2021low} of five patients for alignment and 112 slices of a sixth patient for testing.

\paragraph{Solvers.}
Both solvers average $5$ denoiser calls per prediction, as in PnP-Flow~\citep{martin2025pnp}.
They use $N=25$ steps with the CelebA prior, for Dog$\rightarrow$Cat deblurring and for CT, $N=50$ steps in the other settings with the AFHQ-Dog prior, and $N=100$ steps for MRI.
PnP-Flow uses $c=8$ for inpainting ($16$ for Dog$\rightarrow$Cat and CelebA$\rightarrow$CelebA), $c=3$ for compressed sensing ($2$ for CelebA$\rightarrow$CelebA), $c=8$ for deblurring, and $c=64$ for phase retrieval ($96$ with the AFHQ-Dog prior).
FLOWER uses $\mu^{\mathrm{F}}_n$, except for MRI ($\mu_1=3$), phase retrieval ($\mu_1=0.1$) and Dog$\rightarrow$Bedroom deblurring ($\mu_1=0.005$), see App.~\ref{app:solvers}.
For CT the solver starts from $t=0.3$.

\paragraph{Alignment.}
We freeze the pretrained model and train LoRA~\citep{hu2021lora} adapters of rank 4 (32 for MRI) in its attention, convolution and time-embedding layers, with the PEFT library~\citep{mangrulkar2022peft}.
We use Adam~\citep{kingma2014adam} with learning rate $10^{-3}$ for $200$ iterations, with mini-batches of 16 measurements (8 for MRI and CT).
The alignment loss uses $K=N$ renoising levels of the solver schedule (Algorithm~\ref{alg:ramp}). Fewer levels give the same PSNR (Table~\ref{tab:ablations_levels}).
Each run uses one NVIDIA L40 GPU.

\paragraph{Choice of parameters.}
The values of $c$ and $\mu_1$ are chosen with the unaligned prior on the 16 validation images (App.~\ref{app:solvers}).
They are larger than in the original papers, which improves the unaligned solver under a mismatched prior.
This choice favors the unaligned baseline. With the original values we expect a larger gap between RAMP and both the unaligned solver and EM-Flow, since EM-Flow would refit the prior to poorer initial reconstructions.
All methods use the same solver settings.
For RAMP and EM-Flow we report the checkpoint with the highest PSNR on the validation images; where no EM-Flow update improves on the starting prior ($^\dagger$ in Table~\ref{tab:natural_large}), we report its final iterate.
Selecting the checkpoint by the smallest measurement residual, which needs no clean images, changes the PSNR by at most $0.11$\,dB for RAMP and $0.26$\,dB for EM-Flow, which is negligible compared to the gains of RAMP.
For INO we use 50 and 100 iterations, which matches the number of steps of the other methods ($25$ to $100$) and gives a comparable complexity.

\begin{table*}[t]
\centering
\caption{RAMP and EM-Flow at different levels of ill-posedness (FLOWER solver). $^\dagger$Final EM-Flow iterate, as in Table~\ref{tab:natural_large}. \textbf{Best}.}
\label{tab:illposedness}
\centering
\setlength{\tabcolsep}{6pt}\renewcommand{\arraystretch}{0.80}\setlength{\aboverulesep}{0.2ex}\setlength{\belowrulesep}{0.3ex}
\resizebox{0.8\textwidth}{!}{%
\begin{tabular}{l ccc@{\hskip 14pt}ccc@{\hskip 14pt}ccc}
\toprule
\rowcolor{white}
 & \multicolumn{3}{c}{\cellcolor{gray!10}Unaligned}
 & \multicolumn{3}{c}{\cellcolor{BrickRed!10}EM-Flow}
 & \multicolumn{3}{c}{\cellcolor{blue!10}RAMP (ours)} \\
\cmidrule(lr){2-4}\cmidrule(lr){5-7}\cmidrule(lr){8-10}
\rowcolor{white}
Level & PSNR$\uparrow$ & SSIM$\uparrow$ & LPIPS$\downarrow$ & PSNR$\uparrow$ & SSIM$\uparrow$ & LPIPS$\downarrow$ & PSNR$\uparrow$ & SSIM$\uparrow$ & LPIPS$\downarrow$ \\
\midrule
\multicolumn{10}{l}{\emph{CelebA$\rightarrow$Bedroom, Gaussian deblurring}} \\
\midrule
$\sigma_{\mathrm{blur}}{=}1.0$ & 32.22 & 0.9240 & 0.0954 & 31.36$^\dagger$ & 0.9143 & 0.1289 & \textbf{32.88} & \textbf{0.9323} & \textbf{0.0727} \\
$\sigma_{\mathrm{blur}}{=}1.5$ & 29.27 & 0.8737 & 0.1769 & 28.51$^\dagger$ & 0.8581 & 0.2216 & \textbf{29.82} & \textbf{0.8850} & \textbf{0.1388} \\
$\sigma_{\mathrm{blur}}{=}2.5$ & 26.31 & 0.7895 & 0.2978 & 25.86$^\dagger$ & 0.7739 & 0.3263 & \textbf{26.81} & \textbf{0.8064} & \textbf{0.2277} \\
\midrule
\multicolumn{10}{l}{\emph{CelebA$\rightarrow$Bedroom, compressed sensing}} \\
\midrule
$m/d{=}0.25$ & 27.26 & 0.8233 & 0.1922 & 26.97$^\dagger$ & 0.8065 & 0.2218 & \textbf{29.56} & \textbf{0.8782} & \textbf{0.1022} \\
$m/d{=}0.15$ & 22.45 & 0.6986 & 0.3355 & 23.27 & 0.6982 & 0.3422 & \textbf{27.18} & \textbf{0.8257} & \textbf{0.1524} \\
$m/d{=}0.10$ & 19.01 & 0.5939 & 0.4713 & 20.37 & 0.6074 & 0.4517 & \textbf{24.76} & \textbf{0.7602} & \textbf{0.2042} \\
\midrule
\multicolumn{10}{l}{\emph{CelebA$\rightarrow$Bedroom, random inpainting}} \\
\midrule
75\% missing & 26.28 & 0.8250 & 0.1399 & 26.58 & 0.8287 & 0.1367 & \textbf{27.35} & \textbf{0.8621} & \textbf{0.0927} \\
85\% missing & 21.78 & 0.6836 & 0.2790 & 22.55 & 0.7017 & 0.2713 & \textbf{24.25} & \textbf{0.7745} & \textbf{0.1632} \\
90\% missing & 18.48 & 0.5378 & 0.4529 & 19.59 & 0.5845 & 0.4345 & \textbf{21.98} & \textbf{0.6796} & \textbf{0.2729} \\
\midrule
\multicolumn{10}{l}{\emph{CelebA$\rightarrow$CelebA, random inpainting}} \\
\midrule
75\% missing & 28.36 & 0.8574 & 0.0756 & 28.15$^\dagger$ & 0.8497 & 0.0904 & \textbf{29.18} & \textbf{0.8867} & \textbf{0.0545} \\
85\% missing & 24.17 & 0.7542 & 0.1197 & 24.46 & 0.7556 & 0.1463 & \textbf{25.80} & \textbf{0.8144} & \textbf{0.0847} \\
90\% missing & 20.55 & 0.6268 & 0.2061 & 21.21 & 0.6442 & 0.2311 & \textbf{23.06} & \textbf{0.7274} & \textbf{0.1294} \\
\midrule
\multicolumn{10}{l}{\emph{LoDoPaB-trained prior $\rightarrow$ knee MRI}} \\
\midrule
$R{=}2$ & 32.88 & 0.7859 & 0.1931 & 33.39 & 0.7893 & 0.2153 & \textbf{35.86} & \textbf{0.8757} & \textbf{0.0674} \\
$R{=}4$ & 29.10 & 0.6794 & 0.2482 & 30.79 & 0.7178 & 0.2496 & \textbf{31.66} & \textbf{0.7657} & \textbf{0.1185} \\
$R{=}8$ & 28.19 & 0.6421 & 0.2792 & 29.74 & 0.6826 & 0.2966 & \textbf{29.88} & \textbf{0.6889} & \textbf{0.1599} \\
\midrule
\multicolumn{10}{l}{\emph{LoDoPaB-trained prior $\rightarrow$ AAPM CT}} \\
\midrule
64 views & 39.40 & 0.9168 & 0.0352 & 40.00 & 0.9453 & 0.0338 & \textbf{41.26} & \textbf{0.9586} & \textbf{0.0214} \\
32 views & 37.89 & 0.8998 & 0.0500 & 38.27 & 0.9292 & 0.0510 & \textbf{39.86} & \textbf{0.9479} & \textbf{0.0290} \\
16 views & 34.96 & 0.8565 & 0.0831 & 35.77 & 0.8989 & 0.0862 & \textbf{37.05} & \textbf{0.9224} & \textbf{0.0506} \\
\bottomrule
\end{tabular}
}
\end{table*}

\paragraph{Baselines.}
D3IP~\citep{chung2024deep} adapts online on the test images in batches of 16. For each batch it starts from new LoRA adapters and takes $K_{\mathrm{opt}}$ Adam updates with learning rate $10^{-3}$ at every solver step.
The original D3IP uses LoRA adapters of rank 4 and $5$ to $10$ updates per sampling step, with AdamW at learning rates between $10^{-5}$ and $10^{-3}$~\citep[App.~C]{chung2024deep}.
We use the same adapters as for RAMP and EM-Flow (rank 4, and 32 for MRI).
The number of updates of the original paper was not sufficient in our settings. In a sweep on a batch of 16 images, the PSNR of D3IP kept increasing with it.
We therefore use $K_{\mathrm{opt}} = 50$, five to ten times the original number, which performs significantly better at a higher computational cost.
So the D3IP baseline is also tuned to our datasets and settings.
The post-hoc variant reruns the solver with the final weights~\citep[App.~E]{chung2024deep}.
For random inpainting, D3IP fails before it improves. On CelebA$\rightarrow$Bedroom, with $5$ updates per step and the smallest learning rate it stays at the unaligned solver ($21.8$\,dB), and it degrades as soon as the updates become larger, to $18.9$\,dB at learning rate $2\cdot10^{-4}$ and $15.6$\,dB at $10^{-3}$. No setting in a sweep over the number of updates and the learning rate improved on the unaligned solver. The measurement loss stays small in these runs, so the updates fit the observed pixels of the test batch while the unobserved pixels degrade.
INO~\citep{jia2026weak} optimizes the initial noise through a 3-step sampler of the unaligned prior.
EM-Flow uses the same adapters, optimizer and number of iterations as RAMP. We also aligned both methods with learning rates $2\cdot10^{-4}$ and $5\cdot10^{-4}$ on CelebA$\rightarrow$CelebA inpainting, to check that the weaker performance of EM-Flow is not due to the learning rate. EM-Flow gains at most $0.6$\,dB on the validation images, and RAMP gains more in every case.
EM-Flow improves on the unaligned solver on MRI and CT, where the mismatch is the most severe, but in only 3 of the 16 natural-image settings (Tables~\ref{tab:natural_large} and~\ref{tab:medical_large}).
We suspect that EM-based methods learn the general structure of the target well, but fail at the final improvements.
This agrees with the results reported for EM methods~\citep{bai2024expectation, bai2025learning, rozet2024learning}, which train the prior from scratch, where refitting to the reconstructions quickly learns the coarse structure of the target.
In our natural-image settings the pretrained prior already has this structure. The null-space content of the reconstructions comes from the current prior, so refitting to it no longer improves the prior.
In Tables~\ref{tab:natural_large} and~\ref{tab:medical_large}, EM-Flow and D3IP use the stronger unaligned solver of each problem.

\section{Additional Experiments}
\label{app:additional}

This section extends Section~\ref{sec:experiments}.

\subsection{Ill-posedness}
\label{app:illposedness}

In Table~\ref{tab:illposedness} we compare RAMP and EM-Flow as the forward model becomes more ill-posed, with the same forward model at alignment and test time.
RAMP is better than the unaligned solver and EM-Flow at every level of every problem.
For compressed sensing and inpainting, the gap to EM-Flow widens as measurements are removed, so RAMP remains effective in considerably more ill-posed settings.
For MRI the gap shrinks with the acceleration.

\subsection{Measurement noise}
\label{app:noise}

In Table~\ref{tab:noise} we increase the measurement noise by a factor of three.
The RAMP adapter aligned at the original measurement noise still improves the unaligned solver, by $2.8$\,dB on compressed sensing, $1.9$\,dB on CT and $2.6$\,dB on MRI.
Aligning again at the higher measurement noise changes the PSNR by at most $0.3$\,dB.
D3IP, which adapts on each noisy test batch, is $0.3$\,dB above the RAMP adapter aligned at the original measurement noise on compressed sensing and MRI, and $2.3$\,dB below it on CT.
The aligned prior also generalizes to a measurement noise that was not used for the alignment.

\begin{table}[t]
\centering
\caption{Measurement noise three times larger than in the other experiments (PSNR). EM-Flow and RAMP use the adapters aligned at $\times 1$; the last row aligns RAMP again at the test noise, which at $\times 1$ is the row above. $^\dagger$Final EM-Flow iterate. \textbf{Best}, \underline{second-best}.}
\label{tab:noise}
\centering
\setlength{\tabcolsep}{5pt}\renewcommand{\arraystretch}{0.80}\setlength{\aboverulesep}{0.25ex}\setlength{\belowrulesep}{0.35ex}
\resizebox{0.8\columnwidth}{!}{%
\begin{tabular}{l cc}
\toprule
\rowcolor{white}
Measurement noise & $\times 1$ & $\times 3$ \\
\midrule
\multicolumn{3}{l}{\emph{CelebA$\rightarrow$Bedroom, compressed sensing ($m/d{=}0.25$)}} \\
\midrule
\rowcolor{gray!10}
FLOWER (unaligned) & 27.26 & 26.22 \\
\rowcolor{BrickRed!10}
EM-Flow & 26.97$^\dagger$ & 26.03$^\dagger$ \\
\rowcolor{BrickRed!10}
D3IP (online) & \underline{29.31} & \textbf{29.27} \\
\rowcolor{blue!10}
RAMP & \textbf{29.56} & 29.00 \\
\rowcolor{blue!10}
RAMP, aligned at the test noise & -- & \textbf{29.27} \\
\midrule
\multicolumn{3}{l}{\emph{AAPM CT (32 views)}} \\
\midrule
\rowcolor{gray!10}
FLOWER (unaligned) & 37.89 & 35.41 \\
\rowcolor{BrickRed!10}
EM-Flow & \underline{38.27} & 35.95 \\
\rowcolor{BrickRed!10}
D3IP (online) & 37.40 & 34.97 \\
\rowcolor{blue!10}
RAMP & \textbf{39.86} & \underline{37.31} \\
\rowcolor{blue!10}
RAMP, aligned at the test noise & -- & \textbf{37.34} \\
\midrule
\multicolumn{3}{l}{\emph{Knee MRI ($R{=}2$)}} \\
\midrule
\rowcolor{gray!10}
FLOWER (unaligned) & 32.88 & 32.88 \\
\rowcolor{BrickRed!10}
EM-Flow & 33.39 & 33.43 \\
\rowcolor{BrickRed!10}
D3IP (online) & \textbf{37.13} & \textbf{35.81} \\
\rowcolor{blue!10}
RAMP & \underline{35.86} & \underline{35.47} \\
\rowcolor{blue!10}
RAMP, aligned at the test noise & -- & 35.45 \\
\bottomrule
\end{tabular}
}
\end{table}

\subsection{Transfer across forward models and levels of ill-posedness}
\label{app:cross_task}

\begin{table*}[t]
\centering
\caption{Transfer across inverse problems. Rows: problem used for alignment. Columns: test problem (Inp.: inpainting, Deb.: deblurring, PR: phase retrieval). First row: PSNR of the stronger unaligned solver; other rows: change in dB. Bold: aligned and tested on the same problem. Last row: best of the four EM-Flow adapters.}
\label{tab:cross_task_all}
\centering
\setlength{\tabcolsep}{3.2pt}
\small
\resizebox{\textwidth}{!}{%
\begin{tabular}{l@{\hskip 10pt}cccc@{\hskip 10pt}cccc@{\hskip 10pt}cccc@{\hskip 10pt}cccc}
\toprule
Tested on $\rightarrow$ & \multicolumn{4}{c}{CelebA$\rightarrow$Bedroom} & \multicolumn{4}{c}{Dog$\rightarrow$Cat} & \multicolumn{4}{c}{CelebA$\rightarrow$CelebA} & \multicolumn{4}{c}{Dog$\rightarrow$Bedroom} \\
\cmidrule(lr){2-5}\cmidrule(lr){6-9}\cmidrule(lr){10-13}\cmidrule(lr){14-17}
Aligned on $\downarrow$ & Inp. & CS & Deb. & PR & Inp. & CS & Deb. & PR & Inp. & CS & Deb. & PR & Inp. & CS & Deb. & PR \\
\midrule
Unaligned (PSNR) & 22.94 & 27.54 & 29.27 & 26.38 & 23.47 & 27.22 & 29.35 & 28.29 & 27.03 & 27.67 & 31.68 & 28.07 & 23.87 & 27.75 & 29.79 & 29.04 \\
\midrule
RAMP, inpainting & \textbf{$+$1.77} & $+$1.87 & $+$0.58 & $+$2.85 & \textbf{$+$1.34} & $+$1.88 & $+$0.63 & $+$2.25 & \textbf{$+$0.74} & $+$1.70 & $+$0.55 & $+$1.82 & \textbf{$+$1.34} & $+$1.91 & $+$0.16 & $+$2.20 \\
RAMP, CS & $+$1.41 & \textbf{$+$1.81} & $+$0.74 & $+$2.20 & $+$1.36 & \textbf{$+$1.81} & $+$0.59 & $+$2.12 & $+$0.84 & \textbf{$+$2.01} & $+$0.63 & $+$2.17 & $+$1.01 & \textbf{$+$1.80} & $+$0.22 & $+$1.90 \\
RAMP, deblurring & $+$0.65 & $+$0.62 & \textbf{$+$0.55} & $+$0.74 & $+$1.02 & $+$1.25 & \textbf{$+$0.44} & $+$1.17 & $+$0.45 & $+$0.96 & \textbf{$+$0.40} & $+$0.95 & $+$0.44 & $+$0.32 & \textbf{$+$0.06} & $+$0.02 \\
RAMP, phase retrieval & $+$1.65 & $+$1.91 & $+$0.76 & \textbf{$+$2.48} & $+$1.40 & $+$1.87 & $+$0.60 & \textbf{$+$2.14} & $+$0.84 & $+$1.93 & $+$0.63 & \textbf{$+$2.04} & $+$1.13 & $+$2.03 & $+$0.23 & \textbf{$+$2.12} \\
\midrule
EM-Flow, best adapter & $+$0.40 & $-$0.66 & $-$0.35 & $-$0.51 & $+$0.95 & $-$0.06 & $-$0.31 & $-$0.62 & $-$0.15 & $-$0.23 & $-$0.89 & $-$0.40 & $+$1.09 & $+$0.02 & $+$0.05 & $-$0.53 \\
\bottomrule
\end{tabular}
}
\end{table*}

In Table~\ref{tab:cross_task_all} we evaluate each aligned prior on all four inverse problems of its prior$\rightarrow$target combination.
All $16$ RAMP adapters improve the unaligned solver on every test problem.
In $13$ of the $16$ cases an adapter aligned on another problem is at least as good as the one aligned on the test problem.
EM-Flow's adapters are below the unaligned solver on most problems (last row).

\paragraph{Transfer across levels of ill-posedness.}
In Table~\ref{tab:level_transfer} we test the aligned adapters at more ill-posed levels than those used for the alignment.
Compressed sensing and inpainting are on CelebA$\rightarrow$Bedroom with PnP-Flow, and MRI and CT use FLOWER. For $m/d<0.10$ the PnP-Flow step size is scaled with the operator norm for all methods.
The RAMP adapters improve the unaligned solver at every level, by $1.6$ to $2.9$\,dB, and transfer better than the EM-Flow adapters.
An adapter aligned at the test level is $0.1$ to $1.1$\,dB better, except on MRI, where the transferred adapter is better.
The transferred RAMP adapters are better than D3IP, which adapts on the test measurements of the harder level, on compressed sensing, inpainting, CT and MRI at $R{=}8$, while D3IP is better on MRI at $R{=}4$.

\begin{table}[t]
\centering
\caption{Transfer to more ill-posed levels (PSNR). EM-Flow and RAMP use adapters aligned at $m/d{=}0.10$, $85\%$ missing, $R{=}2$ and 64 views, without further updates. Gray: RAMP aligned at the test level, not ranked. $^\dagger$Final EM-Flow iterate. \textbf{Best}, \underline{second-best}.}
\label{tab:level_transfer}
\centering
\setlength{\tabcolsep}{5pt}\renewcommand{\arraystretch}{0.80}\setlength{\aboverulesep}{0.25ex}\setlength{\belowrulesep}{0.35ex}
\resizebox{0.86\columnwidth}{!}{%
\begin{tabular}{l cc@{\hskip 10pt}cc}
\toprule
\rowcolor{white}
 & \multicolumn{2}{c}{Compressed sensing} & \multicolumn{2}{c}{Inpainting} \\
\cmidrule(lr){2-3}\cmidrule(lr){4-5}
\rowcolor{white}
Tested at & $m/d{=}0.07$ & $m/d{=}0.05$ & $90\%$ & $95\%$ \\
\midrule
\rowcolor{gray!10}
PnP-Flow (unaligned) & 25.88 & 24.26 & 20.58 & 16.67 \\
\rowcolor{BrickRed!10}
EM-Flow & 25.59$^\dagger$ & 24.35$^\dagger$ & \underline{21.26} & \underline{18.00} \\
\rowcolor{BrickRed!10}
D3IP (online) & \underline{26.55} & \underline{25.28} & 12.74 & 12.41 \\
\rowcolor{blue!10}
RAMP & \textbf{27.69} & \textbf{26.07} & \textbf{22.77} & \textbf{18.93} \\
\textcolor{gray}{RAMP (test level)} & \textcolor{gray}{27.83} & \textcolor{gray}{26.32} & \textcolor{gray}{22.95} & \textcolor{gray}{20.06} \\
\midrule
\rowcolor{white}
 & \multicolumn{2}{c}{Knee MRI} & \multicolumn{2}{c}{Sparse-view CT} \\
\cmidrule(lr){2-3}\cmidrule(lr){4-5}
\rowcolor{white}
Tested at & $R{=}4$ & $R{=}8$ & 32 views & 16 views \\
\midrule
\rowcolor{gray!10}
FLOWER (unaligned) & 29.10 & 28.19 & 37.89 & 34.96 \\
\rowcolor{BrickRed!10}
EM-Flow & 30.89 & 29.72 & \underline{38.47} & 35.54 \\
\rowcolor{BrickRed!10}
D3IP (online) & \textbf{32.18} & \underline{29.76} & 37.40 & \underline{36.09} \\
\rowcolor{blue!10}
RAMP & \underline{31.95} & \textbf{30.36} & \textbf{39.76} & \textbf{36.56} \\
\textcolor{gray}{RAMP (test level)} & \textcolor{gray}{31.66} & \textcolor{gray}{29.88} & \textcolor{gray}{39.86} & \textcolor{gray}{37.05} \\
\bottomrule
\end{tabular}
}
\end{table}

In the opposite direction (Table~\ref{tab:level_transfer_rev}), the CT adapter aligned with 16 views keeps all of its gain, and the MRI adapter aligned at $R{=}8$ keeps $82$ to $86\%$.

These results show that the aligned prior transfers to forward models and levels of ill-posedness that were not used for the alignment.

\begin{table}[t]
\centering
\caption{Transfer to less ill-posed levels (PSNR). RAMP is aligned at the most ill-posed level ($R{=}8$, 16 views); otherwise as Table~\ref{tab:level_transfer}.}
\label{tab:level_transfer_rev}
\centering
\setlength{\tabcolsep}{5pt}\renewcommand{\arraystretch}{0.80}\setlength{\aboverulesep}{0.25ex}\setlength{\belowrulesep}{0.35ex}
\resizebox{0.86\columnwidth}{!}{%
\begin{tabular}{l cc@{\hskip 10pt}cc}
\toprule
\rowcolor{white}
 & \multicolumn{2}{c}{Knee MRI} & \multicolumn{2}{c}{Sparse-view CT} \\
\cmidrule(lr){2-3}\cmidrule(lr){4-5}
\rowcolor{white}
Tested at & $R{=}4$ & $R{=}2$ & 32 views & 64 views \\
\midrule
\rowcolor{gray!10}
FLOWER (unaligned) & 29.10 & 32.88 & \underline{37.89} & \underline{39.40} \\
\rowcolor{BrickRed!10}
D3IP (online) & \textbf{32.18} & \textbf{37.13} & 37.40 & 37.97 \\
\rowcolor{blue!10}
RAMP & \underline{31.21} & \underline{35.45} & \textbf{39.88} & \textbf{41.29} \\
\textcolor{gray}{RAMP (test level)} & \textcolor{gray}{31.66} & \textcolor{gray}{35.86} & \textcolor{gray}{39.86} & \textcolor{gray}{41.26} \\
\bottomrule
\end{tabular}
}
\end{table}

\subsection{Measured and unmeasured error}
\label{app:nullspace}

We check whether the gain of RAMP comes only from the part of the image that is measured, or also from the part that is never measured.
We split the test error $e=\hat{x}-x$ into the part that the forward model sees, $Pe$, and the part that it does not see, $Qe$, where $P$ projects onto the row space of $A$ and $Q=I-P$.
Table~\ref{tab:nullspace_full} reports how much $\|Pe\|^2$ and $\|Qe\|^2$ change relative to the unaligned solver, and which share of the unaligned error is unmeasured.

\begin{table}[t]
\centering
\caption{Change of the measured and unmeasured test error relative to the unaligned solver, in \% (lower is better). Unmeasured share: fraction of the unaligned error that is unmeasured, in \%. \emph{Mean}: values of Figure~\ref{fig:nullspace_main}.}
\label{tab:nullspace_full}
\centering
\setlength{\tabcolsep}{6pt}\renewcommand{\arraystretch}{0.80}\setlength{\aboverulesep}{0.25ex}\setlength{\belowrulesep}{0.35ex}
\resizebox{\columnwidth}{!}{%
\begin{tabular}{l c >{\columncolor{BrickRed!10}}r >{\columncolor{blue!10}}r >{\columncolor{BrickRed!10}}r >{\columncolor{blue!10}}r}
\toprule
\rowcolor{white}
 & Unmeasured & \multicolumn{2}{c}{Measured error} & \multicolumn{2}{c}{Unmeasured error} \\
\cmidrule(lr){3-4}\cmidrule(lr){5-6}
\rowcolor{white}
Prior$\rightarrow$target & share & \multicolumn{1}{c}{EM-Flow} & \multicolumn{1}{c}{RAMP} & \multicolumn{1}{c}{EM-Flow} & \multicolumn{1}{c}{RAMP} \\
\midrule
\rowcolor{white}
\multicolumn{6}{l}{\emph{Compressed sensing (PnP-Flow)}} \\
\midrule
CelebA$\rightarrow$Bedroom & 94 & $+33$ & $-58$ & $+17$ & $-31$ \\
Dog$\rightarrow$Cat & 94 & $+36$ & $-71$ & $+10$ & $-30$ \\
CelebA$\rightarrow$CelebA & 92 & $+45$ & $-48$ & $+30$ & $-36$ \\
Dog$\rightarrow$Bedroom & 94 & $+34$ & $-55$ & $+10$ & $-31$ \\
\emph{Mean} &  & $+37$ & $-58$ & $+17$ & $-32$ \\
\midrule
\rowcolor{white}
\multicolumn{6}{l}{\emph{Random inpainting (PnP-Flow)}} \\
\midrule
CelebA$\rightarrow$Bedroom & 91 & $+19$ & $-73$ & $-1$ & $-26$ \\
Dog$\rightarrow$Cat & 97 & $+17$ & $-77$ & $-8$ & $-23$ \\
CelebA$\rightarrow$CelebA & 95 & $+46$ & $-53$ & $+10$ & $-10$ \\
Dog$\rightarrow$Bedroom & 93 & $+1$ & $-75$ & $-17$ & $-29$ \\
\emph{Mean} &  & $+21$ & $-70$ & $-4$ & $-22$ \\
\midrule
\rowcolor{white}
\multicolumn{6}{l}{\emph{Deblurring (FLOWER)}} \\
\midrule
CelebA$\rightarrow$Bedroom & 64 & $+33$ & $-23$ & $+12$ & $-5$ \\
Dog$\rightarrow$Cat & 63 & $+18$ & $-27$ & $-1$ & $-3$ \\
CelebA$\rightarrow$CelebA & 67 & $+59$ & $-16$ & $+21$ & $-5$ \\
Dog$\rightarrow$Bedroom & 97 & $+4$ & $-6$ & $+6$ & $-2$ \\
\midrule
\rowcolor{white}
\multicolumn{6}{l}{\emph{Medical (FLOWER)}} \\
\midrule
Sparse-view CT & 48 & $-13$ & $-40$ & $-3$ & $-32$ \\
Knee MRI ($R{=}2$) & 25 & $-14$ & $-65$ & $-4$ & $-7$ \\
\bottomrule
\end{tabular}
}
\end{table}

For compressed sensing and inpainting, more than $90\%$ of the unaligned error is unmeasured, so most of the improvement has to come from there.
RAMP reduces the unmeasured error in every row, by $23$ to $36\%$ ($10\%$ for CelebA$\rightarrow$CelebA inpainting), and by $32\%$ on CT.
EM-Flow increases the unmeasured error for compressed sensing and changes it by $-17$ to $+10\%$ for inpainting.
Figure~\ref{fig:nullspace_main} shows the means over the four prior$\rightarrow$target combinations.

Deblurring and MRI behave differently.
A blur has no exact null space, so we split the error at the frequency $f_{\mathrm{cut}}$ above which the blurred target spectrum falls below the noise floor ($0.262$ cycles/pixel for CelebA$\rightarrow$Bedroom and Dog$\rightarrow$Cat, $0.246$ for CelebA$\rightarrow$CelebA, and $0.199$ for Dog$\rightarrow$Bedroom, where the blur is stronger).
Most of the difference between the spectra of the training images of the prior and of the target images lies above this cutoff ($85\%$ for CelebA$\rightarrow$Bedroom and $76\%$ for Dog$\rightarrow$Cat), and RAMP reduces the error there by only $2$ to $5\%$.
On MRI, three quarters of the unaligned error is measured, and most of the gain of RAMP is in the measured part as well.
Phase retrieval is nonlinear and not included.

\subsection{Data efficiency and acceleration}
\label{app:ablations}

We study two ways of making the alignment cheaper: fewer renoising levels in each update (Table~\ref{tab:ablations_levels}), and fewer alignment measurements (Table~\ref{tab:ablations_images}).
We also evaluate RAMP on a larger test set (Table~\ref{tab:split}).

\begin{table}[t]
\centering
\caption{RAMP with fewer renoising levels $K$ in each update, as a share of $N$ (test PSNR). \textbf{Best} in each row.}
\label{tab:ablations_levels}
\centering
\setlength{\tabcolsep}{3.5pt}\renewcommand{\arraystretch}{0.80}\setlength{\aboverulesep}{0.25ex}\setlength{\belowrulesep}{0.35ex}
\resizebox{\columnwidth}{!}{%
\begin{tabular}{l@{\hskip 5pt}l@{\hskip 5pt}l >{\columncolor{gray!10}}c >{\columncolor{blue!10}}c >{\columncolor{blue!10}}c >{\columncolor{blue!10}}c >{\columncolor{blue!10}}c}
\toprule
\rowcolor{white}
 & & & & \multicolumn{4}{c}{RAMP, share of the levels} \\
\cmidrule(lr){5-8}
\rowcolor{white}
Prior$\rightarrow$target & & Solver & \multicolumn{1}{c}{Unaligned} & \multicolumn{1}{c}{1.0} & \multicolumn{1}{c}{0.5} & \multicolumn{1}{c}{0.25} & \multicolumn{1}{c}{0.1} \\
\midrule
CelebA$\rightarrow$Bedroom & CS & PnP-Flow & 27.54 & \textbf{29.35} & 29.33 & 29.31 & \textbf{29.35} \\
CelebA$\rightarrow$Bedroom & Inp. & FLOWER & 21.78 & \textbf{24.25} & 24.19 & 24.20 & 24.19 \\
Dog$\rightarrow$Cat & PR & FLOWER & 27.95 & 30.15 & \textbf{30.24} & 30.20 & 30.10 \\
CelebA$\rightarrow$CelebA & Inp. & FLOWER & 24.17 & 25.80 & 25.82 & 25.81 & \textbf{25.86} \\
\bottomrule
\end{tabular}
}
\end{table}

\paragraph{Fewer renoising levels.}
By default the alignment loss uses $K=N$ renoising levels, which adds $N$ forward and $N$ backward passes to every iteration.
Table~\ref{tab:ablations_levels} shows that fewer levels are sufficient. With a tenth of them the PSNR changes by at most $0.06$\,dB.
In our runs the alignment stage takes $37$ to $40\%$ of the time of an iteration, so a tenth of the levels would shorten the alignment by about a third.
All our experiments use $K=N$, so all of them could be accelerated in this way.

\begin{table}[t]
\centering
\caption{RAMP with fewer alignment images (test PSNR). \textbf{Best} in each row.}
\label{tab:ablations_images}
\centering
\setlength{\tabcolsep}{3.5pt}\renewcommand{\arraystretch}{0.80}\setlength{\aboverulesep}{0.25ex}\setlength{\belowrulesep}{0.35ex}
\resizebox{0.92\columnwidth}{!}{%
\begin{tabular}{l@{\hskip 5pt}l@{\hskip 5pt}l >{\columncolor{gray!10}}c >{\columncolor{blue!10}}c >{\columncolor{blue!10}}c >{\columncolor{blue!10}}c}
\toprule
\rowcolor{white}
 & & & & \multicolumn{3}{c}{RAMP, alignment images} \\
\cmidrule(lr){5-7}
\rowcolor{white}
Prior$\rightarrow$target & & Solver & \multicolumn{1}{c}{Unaligned} & \multicolumn{1}{c}{64} & \multicolumn{1}{c}{256} & \multicolumn{1}{c}{528} \\
\midrule
CelebA$\rightarrow$Bedroom & CS & PnP-Flow & 27.54 & 29.21 & 29.27 & \textbf{29.35} \\
CelebA$\rightarrow$Bedroom & Deb. & FLOWER & 29.27 & 29.75 & \textbf{29.85} & 29.82 \\
Dog$\rightarrow$Cat & PR & FLOWER & 27.95 & 29.96 & 30.13 & \textbf{30.15} \\
CelebA$\rightarrow$CelebA & Inp. & FLOWER & 24.17 & 25.72 & \textbf{25.87} & 25.80 \\
CelebA$\rightarrow$CelebA & PR & FLOWER & 26.46 & 29.69 & \textbf{29.91} & 29.89 \\
\bottomrule
\end{tabular}
}
\end{table}

\paragraph{Fewer alignment measurements.}
Table~\ref{tab:ablations_images} gives the numbers behind the middle panel of Figure~\ref{fig:analysis_main}.
With 64 measurements RAMP reaches $87$ to $95\%$ of the gain obtained with 528, and with 256 it is within $0.1$\,dB.
On CT, in a separate split of the same AAPM slices, a prior aligned on the first 128 slices, which come from one patient, improves the unaligned solver from $37.17$ to $38.82$\,dB on 1070 slices of the five other patients.

\paragraph{Scaling the test set.}
\label{app:testset}
The results of Table~\ref{tab:natural_large} use 176 test images per target (48 for CelebA).
On CelebA$\rightarrow$Bedroom we also align on 128 images and test on 1056 images: the 176 test images of Table~\ref{tab:natural_large}, 394 former alignment images and 486 images not used before (Table~\ref{tab:split}).
Because of its cost, we run this experiment for three inverse problems.
The PSNR gain of RAMP over the unaligned solver is $1.71$, $1.70$ and $0.53$\,dB, against $1.77$, $1.81$ and $0.55$\,dB in Table~\ref{tab:natural_large}, with 4 times fewer alignment images.
The gains in SSIM and LPIPS are as large as in Table~\ref{tab:natural_large} or larger.
RAMP improves the PSNR on $99$--$100\%$ of the test images.
These results confirm that the gains of RAMP in Table~\ref{tab:natural_large} are not due to the small test set.

\begin{table*}[t]
\centering
\caption{Results on CelebA$\rightarrow$Bedroom with 128 alignment images, on 1056 test images (PSNR/SSIM/LPIPS). The unaligned solver, EM-Flow and RAMP use PnP-Flow for inpainting and compressed sensing and FLOWER for deblurring. $^\dagger$Final EM-Flow iterate, as in Table~\ref{tab:natural_large}. \textbf{Best}, \underline{second-best}.}
\label{tab:split}
\centering
\setlength{\tabcolsep}{5.5pt}\renewcommand{\arraystretch}{0.80}\setlength{\aboverulesep}{0.25ex}\setlength{\belowrulesep}{0.35ex}
\resizebox{0.77\textwidth}{!}{%
\begin{tabular}{lccc@{\hskip 12pt}ccc@{\hskip 12pt}ccc}
\toprule
\rowcolor{white}
\multicolumn{1}{l}{Method / Task}
& \multicolumn{3}{c}{\thead{Random Inpainting}}
& \multicolumn{3}{c}{\thead{Compressed Sensing}}
& \multicolumn{3}{c}{\thead{Gaussian Deblurring}} \\
\cmidrule(lr){2-4}\cmidrule(lr){5-7}\cmidrule(lr){8-10}
\rowcolor{white}
& PSNR$\uparrow$ & SSIM$\uparrow$ & LPIPS$\downarrow$
& PSNR$\uparrow$ & SSIM$\uparrow$ & LPIPS$\downarrow$
& PSNR$\uparrow$ & SSIM$\uparrow$ & LPIPS$\downarrow$ \\
\midrule
\rowcolor{gray!10}
Unaligned solver
 & \underline{22.67} & \underline{0.6690} & \underline{0.3610}
 & 27.10 & 0.8012 & 0.2181
 & 28.90 & 0.8649 & 0.1894 \\
\rowcolor{BrickRed!10}
EM-Flow
 & 22.65 & 0.6555 & 0.3955
 & 26.39$^\dagger$ & 0.7795 & 0.2606
 & 28.16$^\dagger$ & 0.8491 & 0.2353 \\
\rowcolor{BrickRed!10}
D3IP (online)
 & 13.07 & 0.2524 & 1.0417
 & \underline{27.66} & \underline{0.8101} & \underline{0.1374}
 & \underline{29.27} & \underline{0.8746} & \underline{0.1546} \\
\rowcolor{blue!10}
RAMP (ours)
 & \textbf{24.38} & \textbf{0.7563} & \textbf{0.1867}
 & \textbf{28.80} & \textbf{0.8502} & \textbf{0.1111}
 & \textbf{29.42} & \textbf{0.8765} & \textbf{0.1494} \\
\bottomrule
\end{tabular}
}
\end{table*}

\subsection{Per-image comparison and stability}
\label{app:stability}

\paragraph{Per-image comparison.}
We also compare the methods on each test image, in PSNR, SSIM and LPIPS.
Against the unaligned solver, RAMP has the higher PSNR on every test image in 14 of the 18 settings of Tables~\ref{tab:natural_large} and~\ref{tab:medical_large}.
In three other settings it is lower on one or two images, by at most $1.3$\,dB.
The exception is Dog$\rightarrow$Bedroom deblurring, where the mean gain is $0.06$\,dB and RAMP is better on 123 of the 176 images, with losses of at most $0.8$\,dB.
RAMP has the higher SSIM on every image except in the two Bedroom deblurring settings (175 and 149 of 176 images), and the lower LPIPS on all images but one.
Against EM-Flow, RAMP has the higher PSNR on every image in 15 settings and on at least 162 of 176 images in the other three.
Against D3IP, the result depends on the problem. RAMP is better on every image for inpainting and CT, and on at least $82\%$ of the images for compressed sensing and deblurring.
D3IP is better on 94 of the 96 MRI slices.
On phase retrieval with the CelebA prior the two are close: RAMP has the higher PSNR on 100 of 176 Bedroom images and on 22 of 48 CelebA images, and D3IP has the lower LPIPS on most of them.

\paragraph{Seeds and rank.}
On CelebA$\rightarrow$Bedroom compressed sensing and on CT, we repeat the alignment with two more random seeds; the test PSNR changes by at most $0.11$\,dB ($29.35$, $29.33$ and $29.42$\,dB on compressed sensing; $39.86$, $39.83$ and $39.75$\,dB on CT), and LoRA ranks between $1$ and $64$ change it by at most $0.35$\,dB. On MRI, ranks 32 and 64 differ by less than $0.1$\,dB on the validation images.

\subsection{Qualitative results}
\label{app:qualitative}

\begin{figure*}[p]
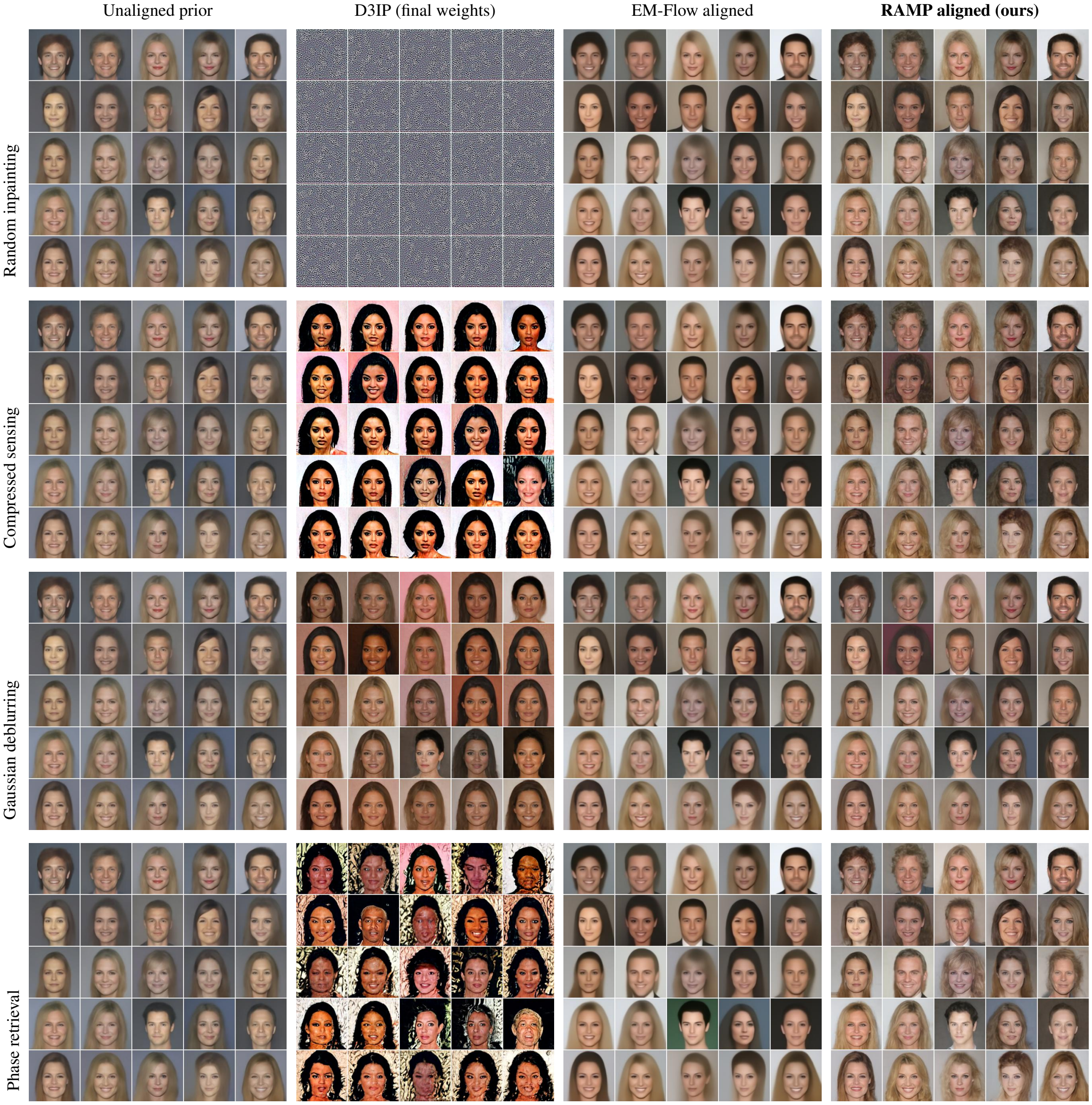

\centering
\setlength{\tabcolsep}{2pt}
\renewcommand{\arraystretch}{1}
\begin{tabular}{@{}r@{\hspace{4pt}}cccc@{}}
& \scriptsize Unaligned prior & \scriptsize D3IP (final weights) & \scriptsize EM-Flow aligned & \scriptsize \textbf{RAMP aligned (ours)} \\[2pt]
\rotatebox{90}{\scriptsize\hspace{4pt}Random inpainting} & \UncondRow{face2face_RI}{0.21\textwidth} \\[2pt]
\rotatebox{90}{\scriptsize\hspace{4pt}Compressed sensing} & \UncondRow{face2face_CS}{0.21\textwidth} \\[2pt]
\rotatebox{90}{\scriptsize\hspace{4pt}Gaussian deblurring} & \UncondRow{face2face_DB}{0.21\textwidth} \\[2pt]
\rotatebox{90}{\scriptsize\hspace{4pt}Phase retrieval} & \UncondRow{face2face_PR}{0.21\textwidth} \\
\end{tabular}
\caption{Unconditional samples of the CelebA prior before and after alignment on CelebA measurements, one row per inverse problem used for alignment, from the same noise. D3IP: the prior with its final weights.}
\label{fig:uncond_app_main}
\end{figure*}

Figure~\ref{fig:uncond_app_main} shows unconditional samples of the CelebA prior after alignment on each of the four inverse problems, including the prior with the final weights of D3IP. All models use the same noise seeds.
RAMP arrives at an intermediate prior between the pretrained prior and the target distribution.
On its own, this prior is not an expressive generative model of the target, and its unconditional samples are not realistic target images, in particular when the prior comes from a different dataset.
It still improves the solution of inverse problems on the target, which is the goal of the alignment (Section~\ref{sec:realign}).

\begin{figure*}[p]
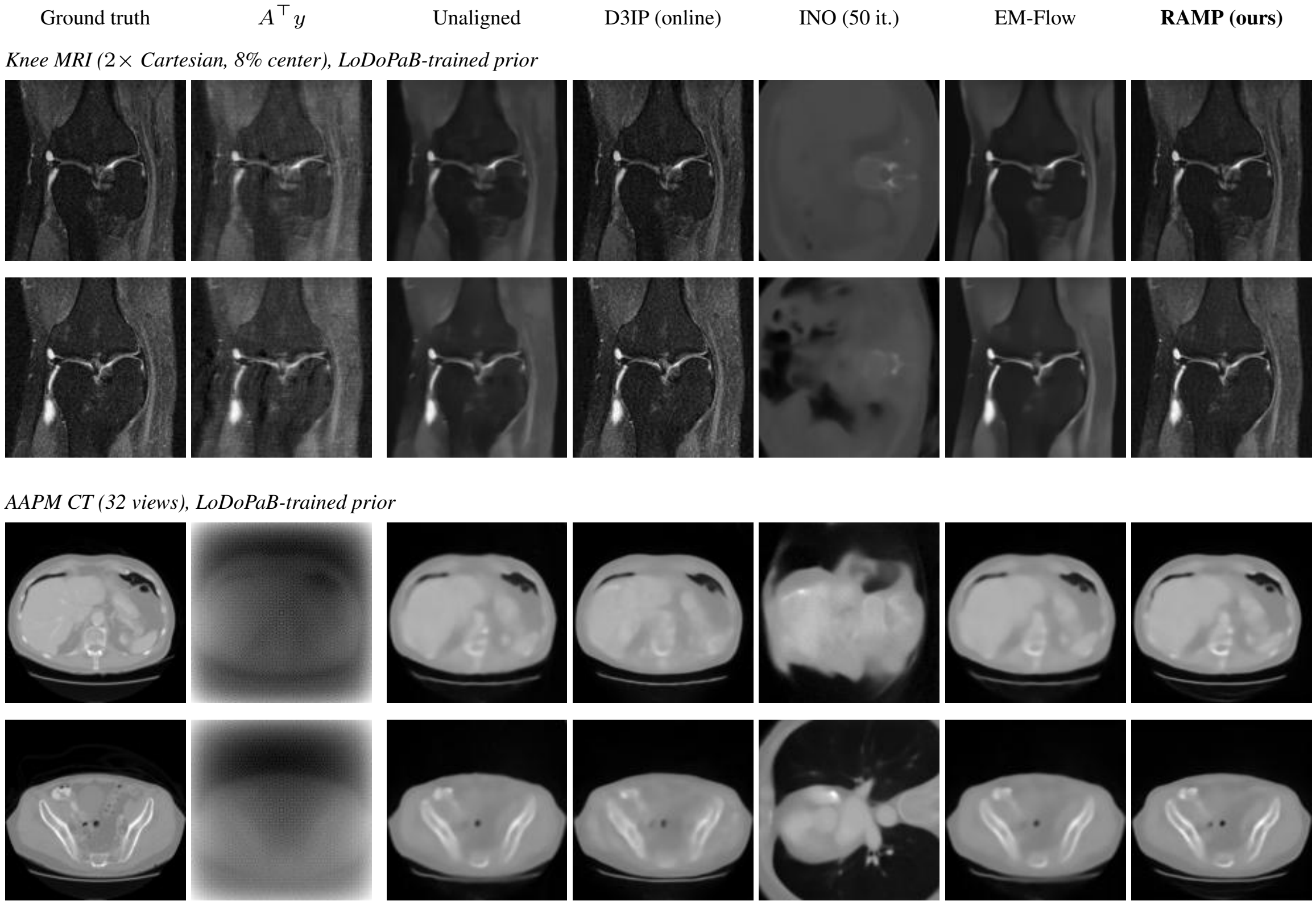

\centering
\setlength{\tabcolsep}{1pt}
\renewcommand{\arraystretch}{1}
\begin{tabular}{c@{\hspace{2pt}}c@{\hspace{5pt}}ccccc}
\QualHead{Unaligned}
\QualProb{Knee MRI ($2\times$ Cartesian, 8\% center), LoDoPaB-trained prior}
\QualRows{mri_knee}{pnp}{ramp}{\QualImgsApp}
\noalign{\vspace{3pt}}
\QualProb{AAPM CT (32 views), LoDoPaB-trained prior}
\QualRows{ct_lodopab}{pnp}{ramp}{\QualImgsApp}
\end{tabular}
\caption{Medical reconstructions with the LoDoPaB-trained prior (Table~\ref{tab:medical_large}).}
\label{fig:qual_medical}
\end{figure*}

Figures~\ref{fig:qual_zoom_natural} and~\ref{fig:qual_zoom_medical} enlarge regions of test reconstructions, where the differences in fine detail are visible, and Figures~\ref{fig:qual_zoom_natural_full} and~\ref{fig:qual_zoom_medical_full} show the full reconstructions of these images.
The reconstructions of RAMP contain fine, high-frequency details that are missing from the smoother reconstructions of the unaligned solver and EM-Flow, in agreement with its higher PSNR and SSIM.
On natural images the reconstructions of RAMP also look better, which is reflected in its lower LPIPS, so RAMP improves both the reconstruction accuracy and the visual quality.
D3IP recovers details as well, but on some images it shows artifacts although its PSNR is high, e.g., for Dog$\rightarrow$Bedroom compressed sensing in Figure~\ref{fig:qual_zoom_natural}.
On knee MRI and CT (Figure~\ref{fig:qual_zoom_medical}), RAMP recovers small structures that the unaligned solver and EM-Flow blur, which is important for medical images.
Figures~\ref{fig:qual_face2bed}--\ref{fig:qual_face2face} show reconstructions for every prior$\rightarrow$target combination and inverse problem of Table~\ref{tab:natural_large}, and Figure~\ref{fig:qual_medical} shows knee MRI and CT reconstructions (Table~\ref{tab:medical_large}). Phase retrieval has no back-projection, so its $A^\top y$ column is black.

\newcommand{\ZI}[1]{\includegraphics[width=0.115\textwidth]{images_figure/zoom/#1.png}}

\begin{figure*}[p]
\centering
\setlength{\tabcolsep}{1pt}
\renewcommand{\arraystretch}{1}
\begin{tabular}{c@{\hspace{5pt}}cccccc}
\scriptsize Ground truth (full) & \scriptsize Ground truth & \scriptsize Unaligned & \scriptsize D3IP (online) & \scriptsize INO (50 it.) & \scriptsize EM-Flow & \scriptsize \textbf{RAMP (ours)} \\[2pt]
\multicolumn{7}{l}{\scriptsize\emph{CelebA $\rightarrow$ Bedroom, random inpainting (85\% of pixels missing)}} \\[1pt]
\ZI{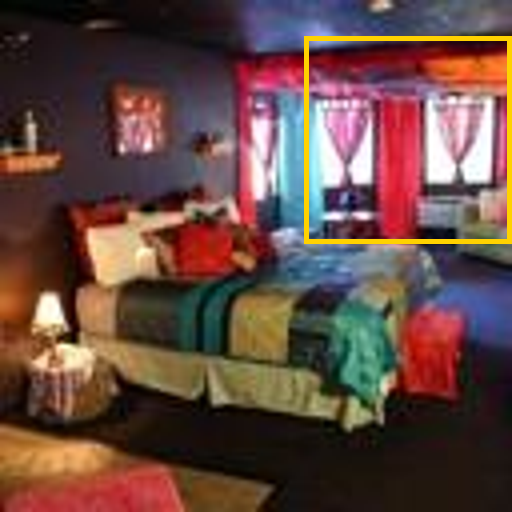} & \ZI{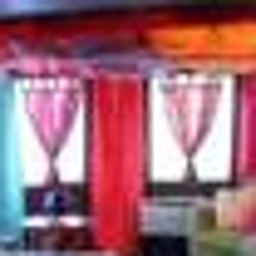} & \ZI{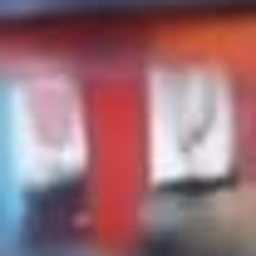} & \ZI{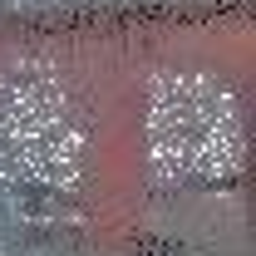} & \ZI{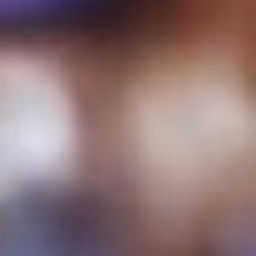} & \ZI{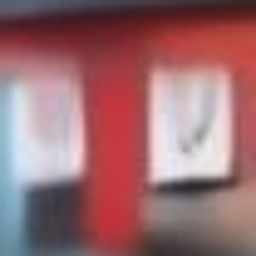} & \ZI{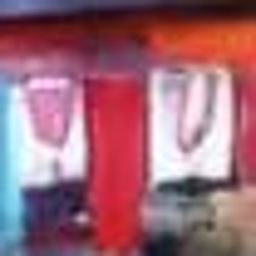} \\[2pt]
\ZI{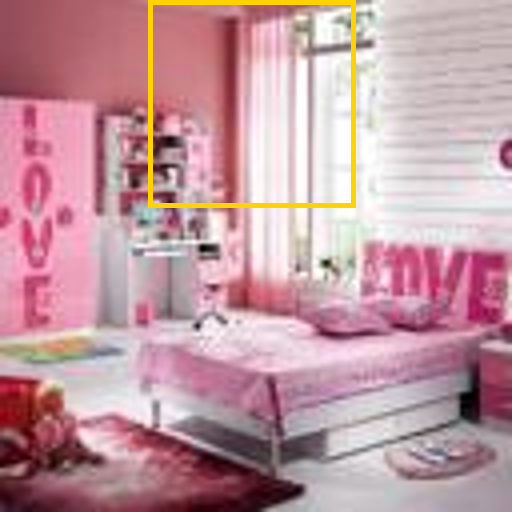} & \ZI{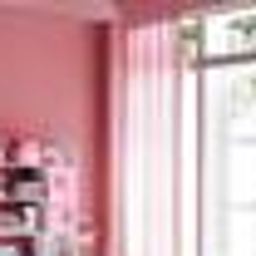} & \ZI{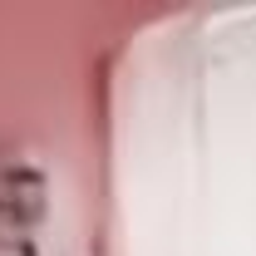} & \ZI{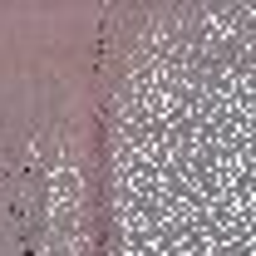} & \ZI{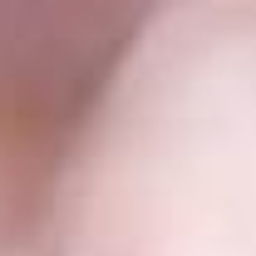} & \ZI{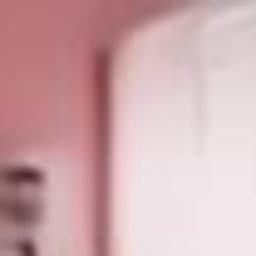} & \ZI{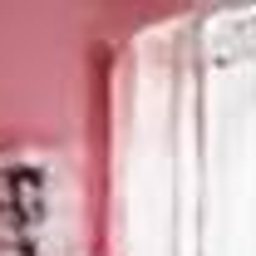} \\[2pt]
\multicolumn{7}{l}{\scriptsize\emph{CelebA $\rightarrow$ Bedroom, compressed sensing ($m/d=0.10$)}} \\[1pt]
\ZI{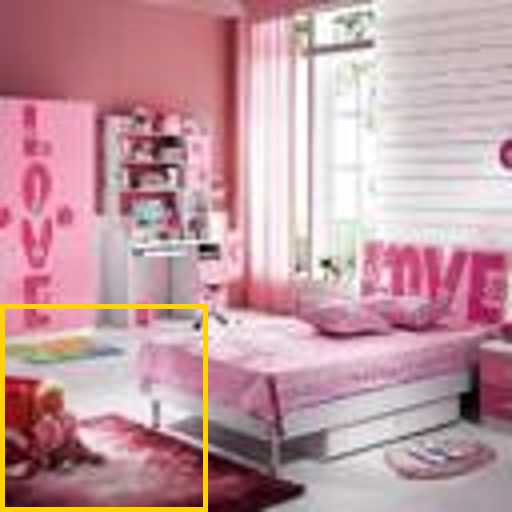} & \ZI{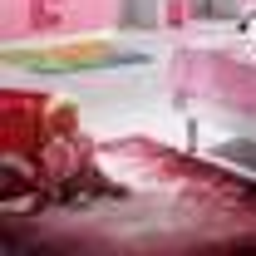} & \ZI{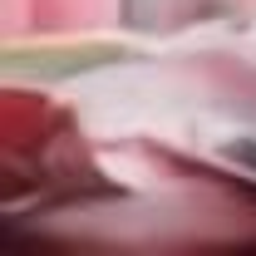} & \ZI{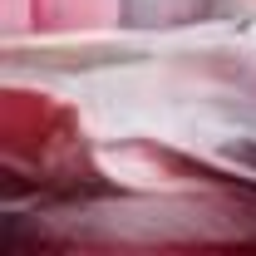} & \ZI{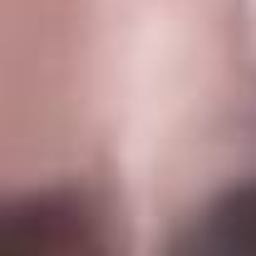} & \ZI{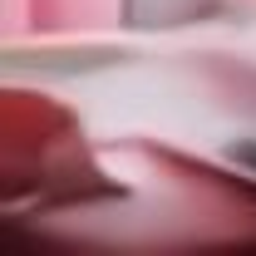} & \ZI{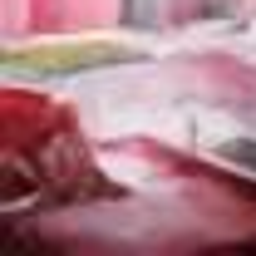} \\[2pt]
\multicolumn{7}{l}{\scriptsize\emph{AFHQ-Dog $\rightarrow$ Bedroom, compressed sensing ($m/d=0.10$)}} \\[1pt]
\ZI{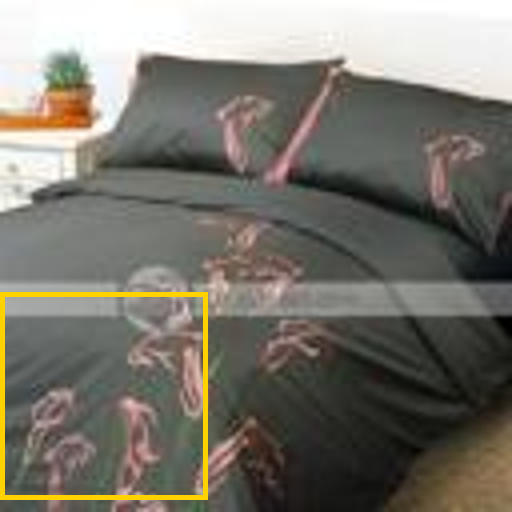} & \ZI{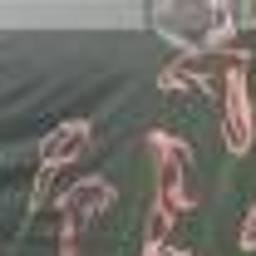} & \ZI{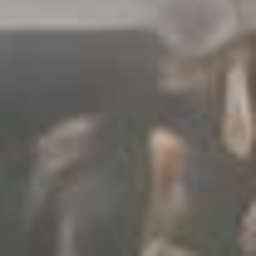} & \ZI{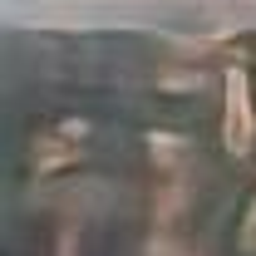} & \ZI{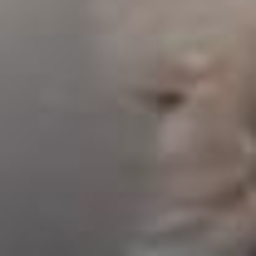} & \ZI{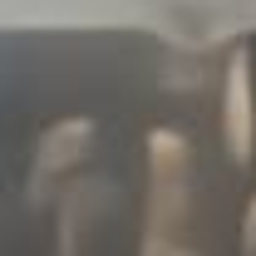} & \ZI{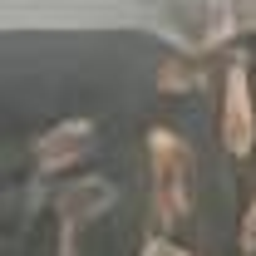} \\[2pt]
\multicolumn{7}{l}{\scriptsize\emph{AFHQ-Dog $\rightarrow$ AFHQ-Cat, random inpainting (90\% of pixels missing)}} \\[1pt]
\ZI{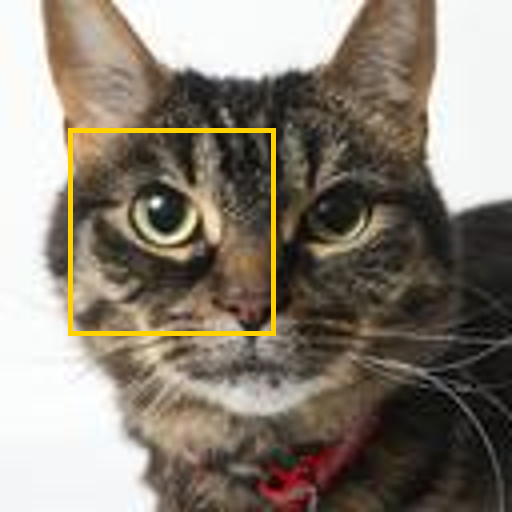} & \ZI{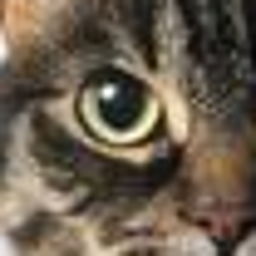} & \ZI{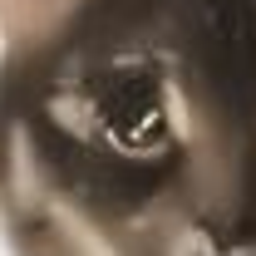} & \ZI{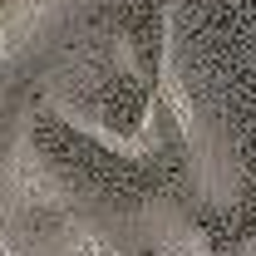} & \ZI{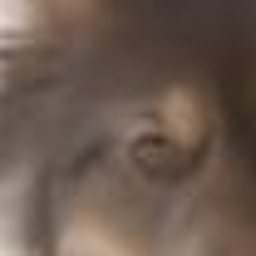} & \ZI{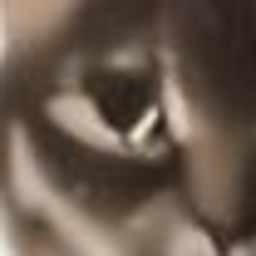} & \ZI{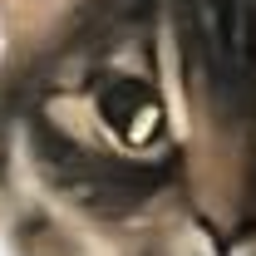} \\[2pt]
\ZI{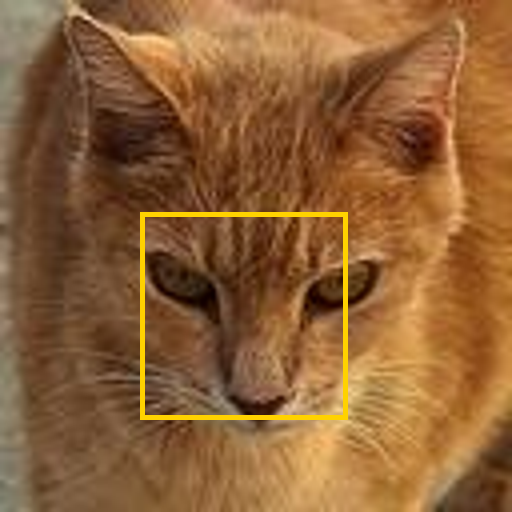} & \ZI{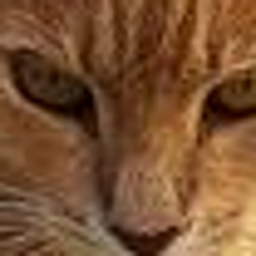} & \ZI{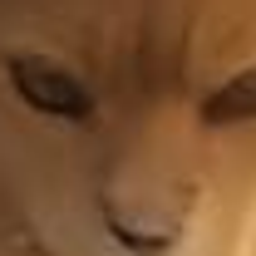} & \ZI{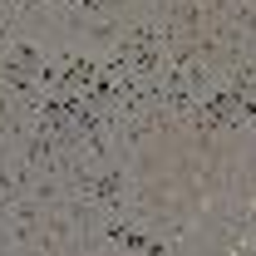} & \ZI{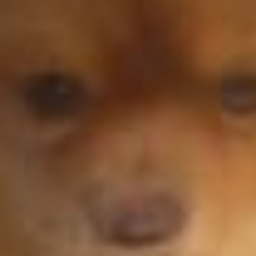} & \ZI{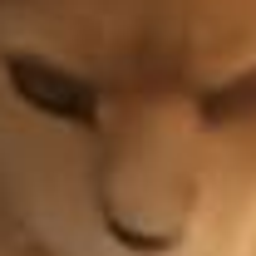} & \ZI{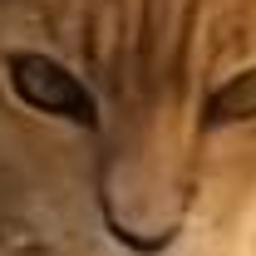} \\[2pt]
\multicolumn{7}{l}{\scriptsize\emph{AFHQ-Dog $\rightarrow$ AFHQ-Cat, compressed sensing ($m/d=0.10$)}} \\[1pt]
\ZI{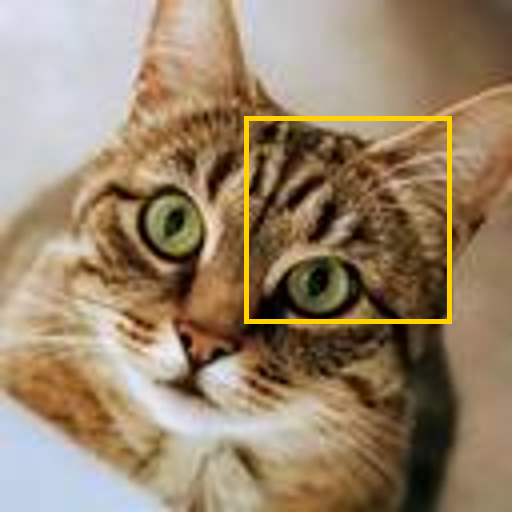} & \ZI{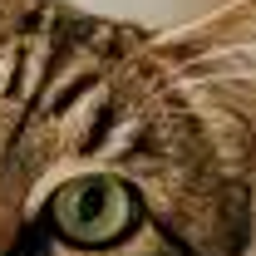} & \ZI{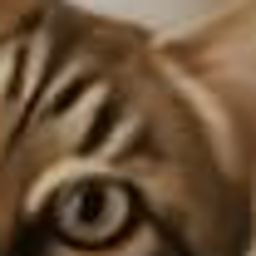} & \ZI{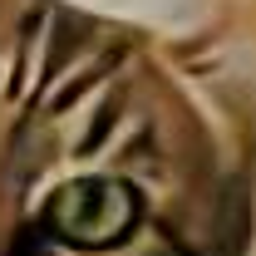} & \ZI{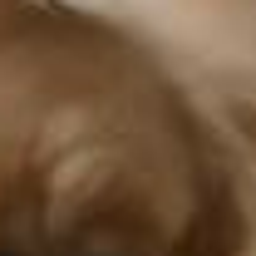} & \ZI{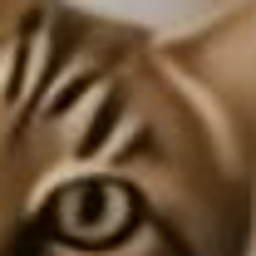} & \ZI{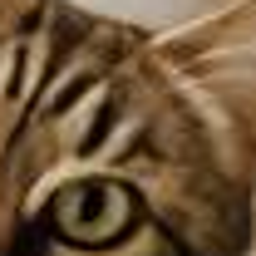} \\[2pt]
\multicolumn{7}{l}{\scriptsize\emph{CelebA $\rightarrow$ CelebA, compressed sensing ($m/d=0.10$)}} \\[1pt]
\ZI{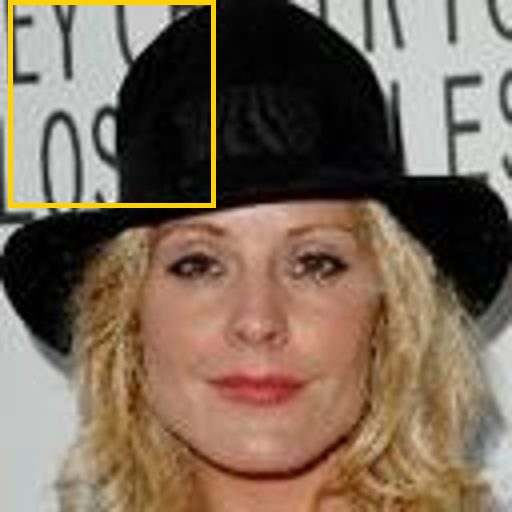} & \ZI{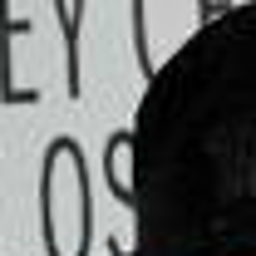} & \ZI{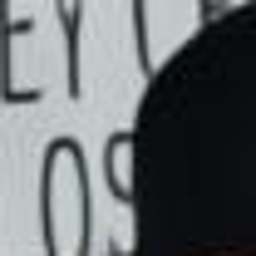} & \ZI{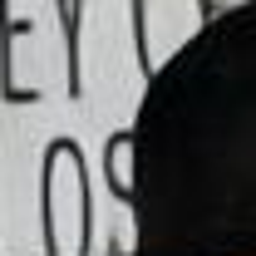} & \ZI{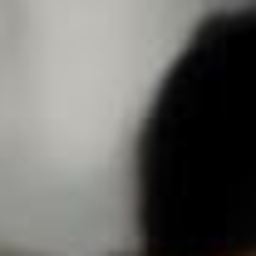} & \ZI{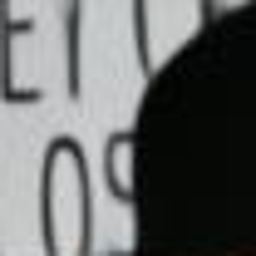} & \ZI{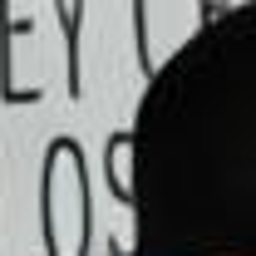} \\[2pt]
\end{tabular}
\caption{Enlarged regions on natural images (settings of Table~\ref{tab:natural_large}, PnP-Flow solver). First column: ground truth with the region marked.}
\label{fig:qual_zoom_natural}
\end{figure*}

\begin{figure*}[p]
\centering
\setlength{\tabcolsep}{1pt}
\renewcommand{\arraystretch}{1}
\begin{tabular}{c@{\hspace{5pt}}cccccc}
\scriptsize Ground truth (full) & \scriptsize Ground truth & \scriptsize Unaligned & \scriptsize D3IP (online) & \scriptsize INO (50 it.) & \scriptsize EM-Flow & \scriptsize \textbf{RAMP (ours)} \\[2pt]
\multicolumn{7}{l}{\scriptsize\emph{LoDoPaB-trained prior $\rightarrow$ knee MRI ($2\times$ Cartesian, 8\% center)}} \\[1pt]
\ZI{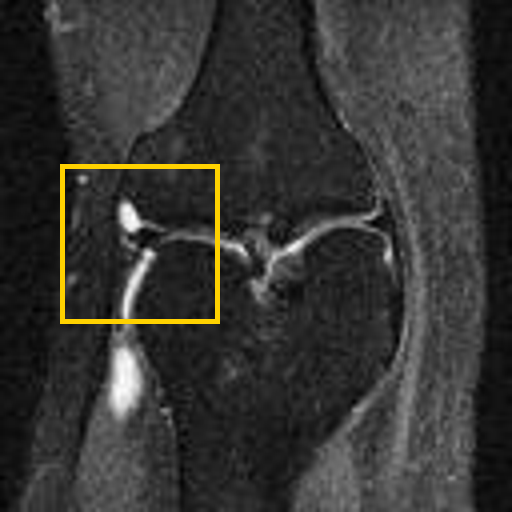} & \ZI{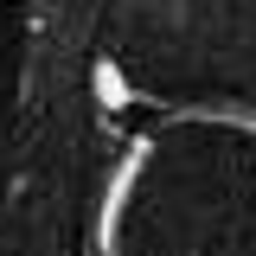} & \ZI{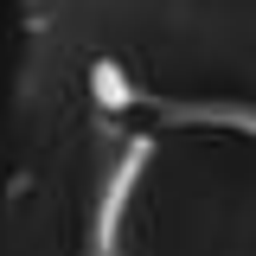} & \ZI{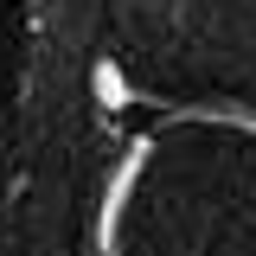} & \ZI{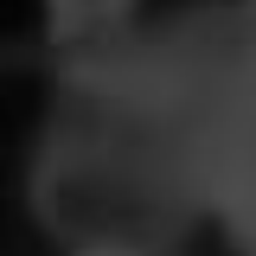} & \ZI{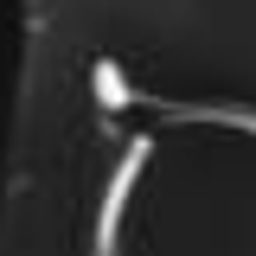} & \ZI{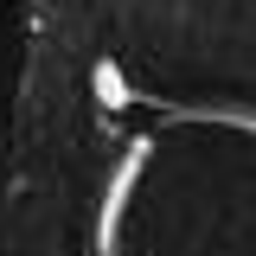} \\[2pt]
\ZI{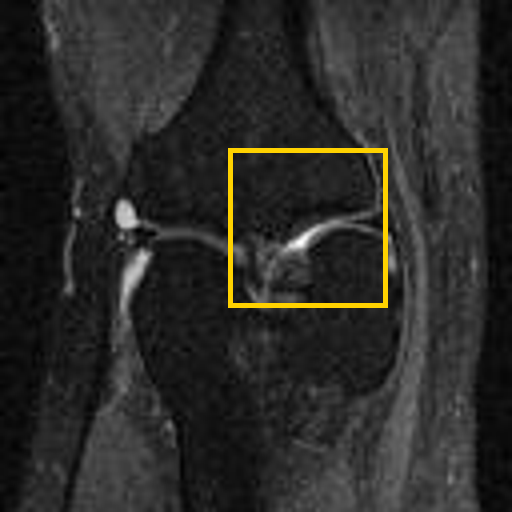} & \ZI{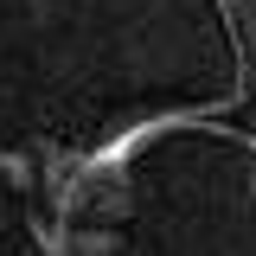} & \ZI{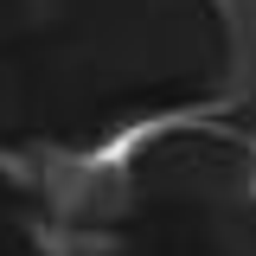} & \ZI{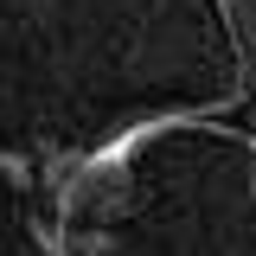} & \ZI{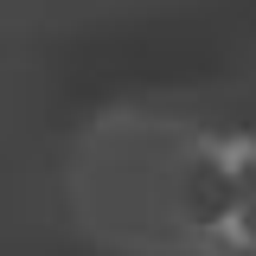} & \ZI{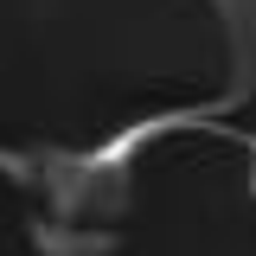} & \ZI{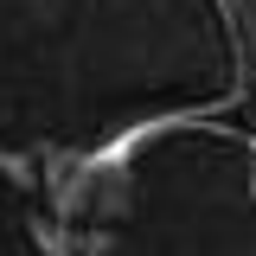} \\[2pt]
\ZI{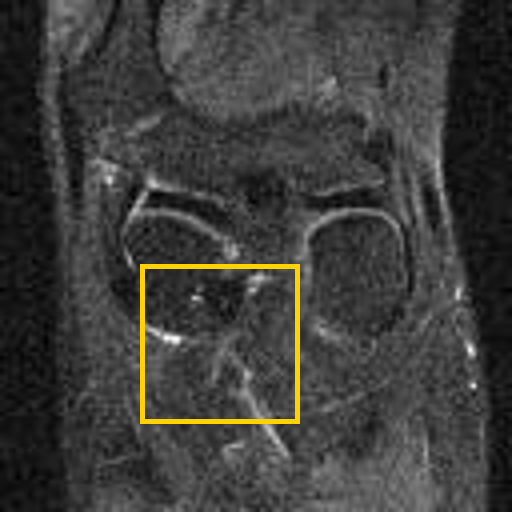} & \ZI{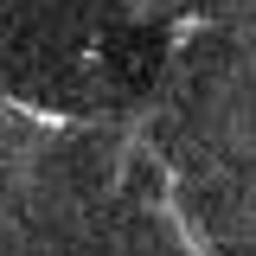} & \ZI{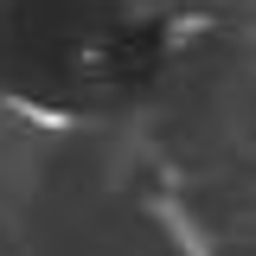} & \ZI{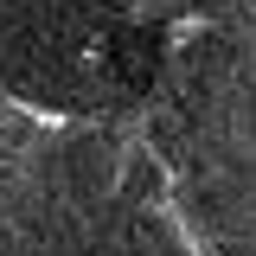} & \ZI{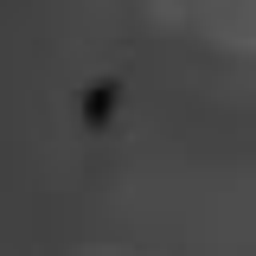} & \ZI{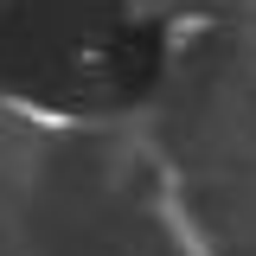} & \ZI{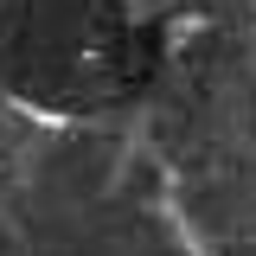} \\[2pt]
\multicolumn{7}{l}{\scriptsize\emph{LoDoPaB-trained prior $\rightarrow$ AAPM CT (32 views)}} \\[1pt]
\ZI{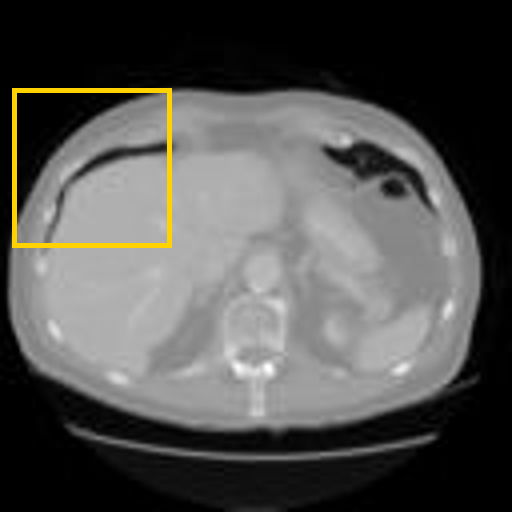} & \ZI{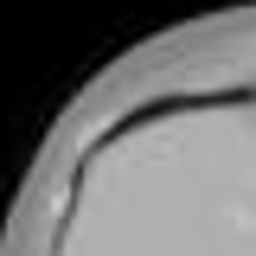} & \ZI{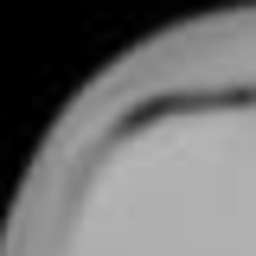} & \ZI{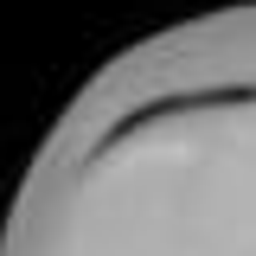} & \ZI{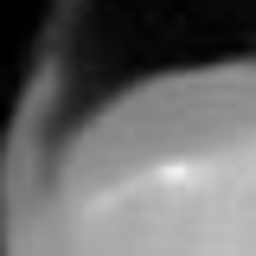} & \ZI{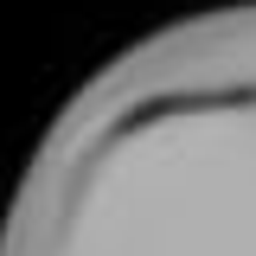} & \ZI{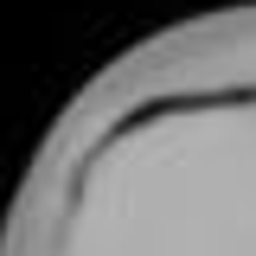} \\[2pt]
\ZI{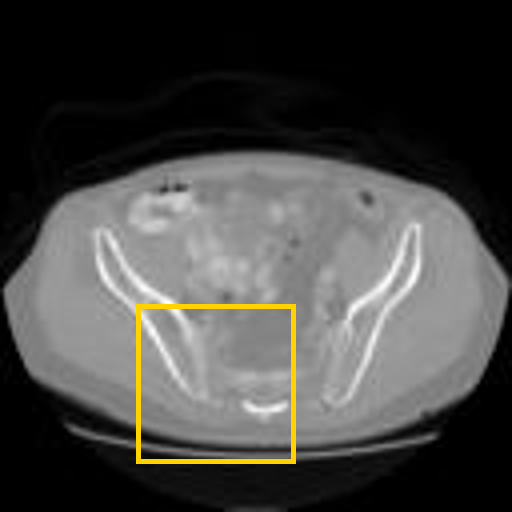} & \ZI{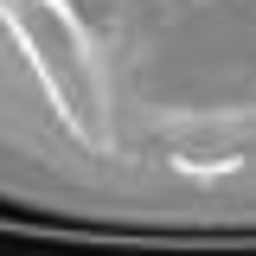} & \ZI{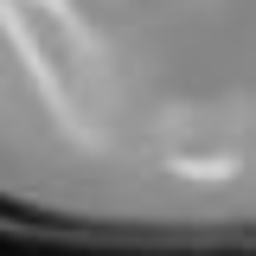} & \ZI{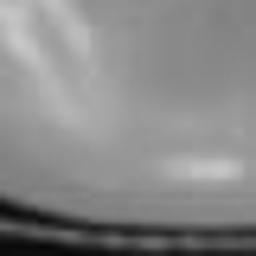} & \ZI{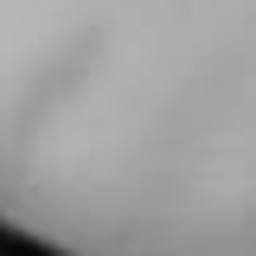} & \ZI{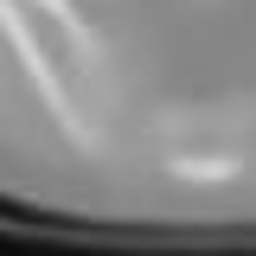} & \ZI{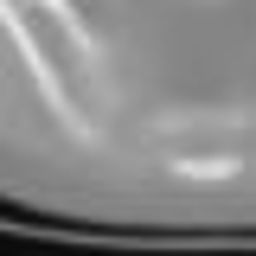} \\[2pt]
\ZI{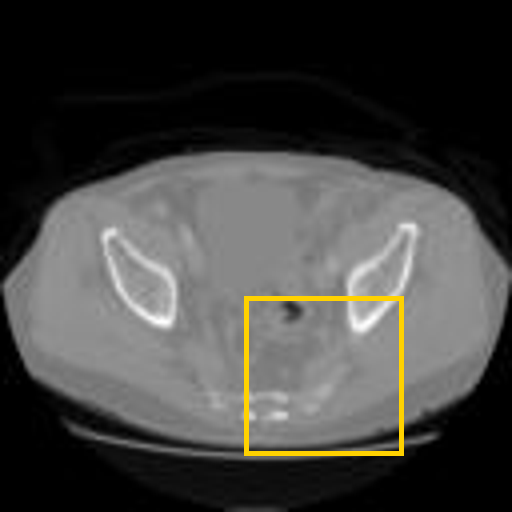} & \ZI{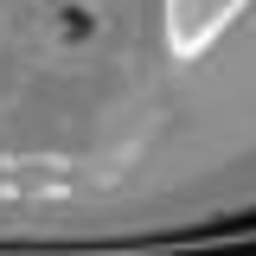} & \ZI{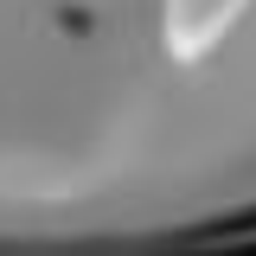} & \ZI{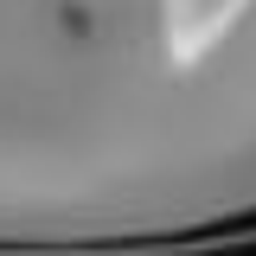} & \ZI{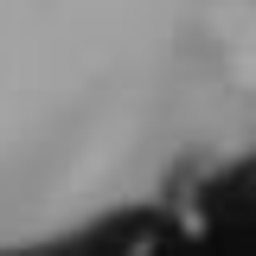} & \ZI{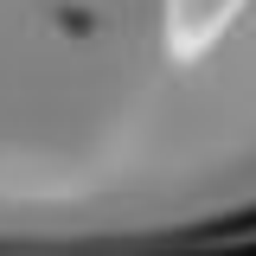} & \ZI{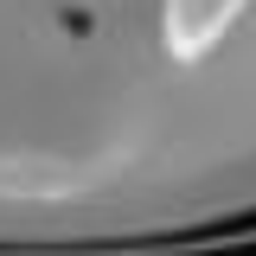} \\[2pt]
\end{tabular}
\caption{Enlarged regions on knee MRI and CT (settings of Table~\ref{tab:medical_large}), arranged as in Figure~\ref{fig:qual_zoom_natural}.}
\label{fig:qual_zoom_medical}
\end{figure*}

\renewcommand{\QualW}{0.12\textwidth}%
\begin{figure*}[p]
\centering
\setlength{\tabcolsep}{1pt}
\renewcommand{\arraystretch}{1}
\begin{tabular}{c@{\hspace{2pt}}c@{\hspace{5pt}}ccccc}
\QualHead{Unaligned}
\QualProb{Random inpainting (85\% of pixels missing), PnP-Flow solver}
\QualRows{face2bed_RI}{pnp}{ramp_pnp}{\QualImgsApp}
\noalign{\vspace{3pt}}
\QualProb{Compressed sensing ($m/d=0.10$), PnP-Flow solver}
\QualRows{face2bed_CS}{pnp}{ramp_pnp}{\QualImgsApp}
\noalign{\vspace{3pt}}
\QualProb{Gaussian deblurring ($\sigma=1.5$\,px), FLOWER solver}
\QualRows{face2bed_DB}{flower}{ramp_flower}{\QualImgsApp}
\noalign{\vspace{3pt}}
\QualProb{Phase retrieval (coded diffraction), PnP-Flow solver}
\QualRows{face2bed_PR}{pnp}{ramp_pnp}{\QualImgsApp}
\end{tabular}
\caption{Reconstructions, CelebA prior $\rightarrow$ LSUN-Bedroom, on test images. ``Unaligned'' is the stronger unaligned solver for each task (named in each block); EM-Flow, D3IP and RAMP use the same solver, and INO uses the unaligned prior with 50 iterations (Table~\ref{tab:natural_large}).}
\label{fig:qual_face2bed}
\end{figure*}

\begin{figure*}[p]
\centering
\setlength{\tabcolsep}{1pt}
\renewcommand{\arraystretch}{1}
\begin{tabular}{c@{\hspace{2pt}}c@{\hspace{5pt}}ccccc}
\QualHead{Unaligned}
\QualProb{Random inpainting (90\% of pixels missing), PnP-Flow solver}
\QualRows{dog2cat_RI}{pnp}{ramp_pnp}{\QualImgsApp}
\noalign{\vspace{3pt}}
\QualProb{Compressed sensing ($m/d=0.10$), PnP-Flow solver}
\QualRows{dog2cat_CS}{pnp}{ramp_pnp}{\QualImgsApp}
\noalign{\vspace{3pt}}
\QualProb{Gaussian deblurring ($\sigma=1.5$\,px), FLOWER solver}
\QualRows{dog2cat_DB}{flower}{ramp_flower}{\QualImgsApp}
\noalign{\vspace{3pt}}
\QualProb{Phase retrieval (coded diffraction), PnP-Flow solver}
\QualRows{dog2cat_PR}{pnp}{ramp_pnp}{\QualImgsApp}
\end{tabular}
\caption{Reconstructions, AFHQ-Dog prior $\rightarrow$ AFHQ-Cat, on test images. ``Unaligned'' is the stronger unaligned solver for each task (named in each block); EM-Flow, D3IP and RAMP use the same solver, and INO uses the unaligned prior with 50 iterations (Table~\ref{tab:natural_large}).}
\label{fig:qual_dog2cat}
\end{figure*}

\begin{figure*}[p]
\centering
\setlength{\tabcolsep}{1pt}
\renewcommand{\arraystretch}{1}
\begin{tabular}{c@{\hspace{2pt}}c@{\hspace{5pt}}ccccc}
\QualHead{Unaligned}
\QualProb{Random inpainting (85\% of pixels missing), FLOWER solver}
\QualRows{dog2bed_RI}{flower}{ramp_flower}{\QualImgsApp}
\noalign{\vspace{3pt}}
\QualProb{Compressed sensing ($m/d=0.10$), PnP-Flow solver}
\QualRows{dog2bed_CS}{pnp}{ramp_pnp}{\QualImgsApp}
\noalign{\vspace{3pt}}
\QualProb{Gaussian deblurring ($\sigma=2.0$\,px), FLOWER solver}
\QualRows{dog2bed_DB}{flower}{ramp_flower}{\QualImgsApp}
\noalign{\vspace{3pt}}
\QualProb{Phase retrieval (coded diffraction), PnP-Flow solver}
\QualRows{dog2bed_PR}{pnp}{ramp_pnp}{\QualImgsApp}
\end{tabular}
\caption{Reconstructions, AFHQ-Dog prior $\rightarrow$ LSUN-Bedroom, on test images. ``Unaligned'' is the stronger unaligned solver for each task (named in each block); EM-Flow, D3IP and RAMP use the same solver, and INO uses the unaligned prior with 50 iterations (Table~\ref{tab:natural_large}).}
\label{fig:qual_dog2bed}
\end{figure*}

\begin{figure*}[p]
\centering
\setlength{\tabcolsep}{1pt}
\renewcommand{\arraystretch}{1}
\begin{tabular}{c@{\hspace{2pt}}c@{\hspace{5pt}}ccccc}
\QualHead{Unaligned}
\QualProb{Random inpainting (85\% of pixels missing), PnP-Flow solver}
\QualRows{face2face_RI}{pnp}{ramp_pnp}{\QualImgsApp}
\noalign{\vspace{3pt}}
\QualProb{Compressed sensing ($m/d=0.10$), PnP-Flow solver}
\QualRows{face2face_CS}{pnp}{ramp_pnp}{\QualImgsApp}
\noalign{\vspace{3pt}}
\QualProb{Gaussian deblurring ($\sigma=1.5$\,px), FLOWER solver}
\QualRows{face2face_DB}{flower}{ramp_flower}{\QualImgsApp}
\noalign{\vspace{3pt}}
\QualProb{Phase retrieval (coded diffraction), PnP-Flow solver}
\QualRows{face2face_PR}{pnp}{ramp_pnp}{\QualImgsApp}
\end{tabular}
\caption{Reconstructions, CelebA prior $\rightarrow$ CelebA (undertrained prior), on test images. ``Unaligned'' is the stronger unaligned solver for each task (named in each block); EM-Flow, D3IP and RAMP use the same solver, and INO uses the unaligned prior with 50 iterations (Table~\ref{tab:natural_large}).}
\label{fig:qual_face2face}
\end{figure*}

\begin{figure*}[p]
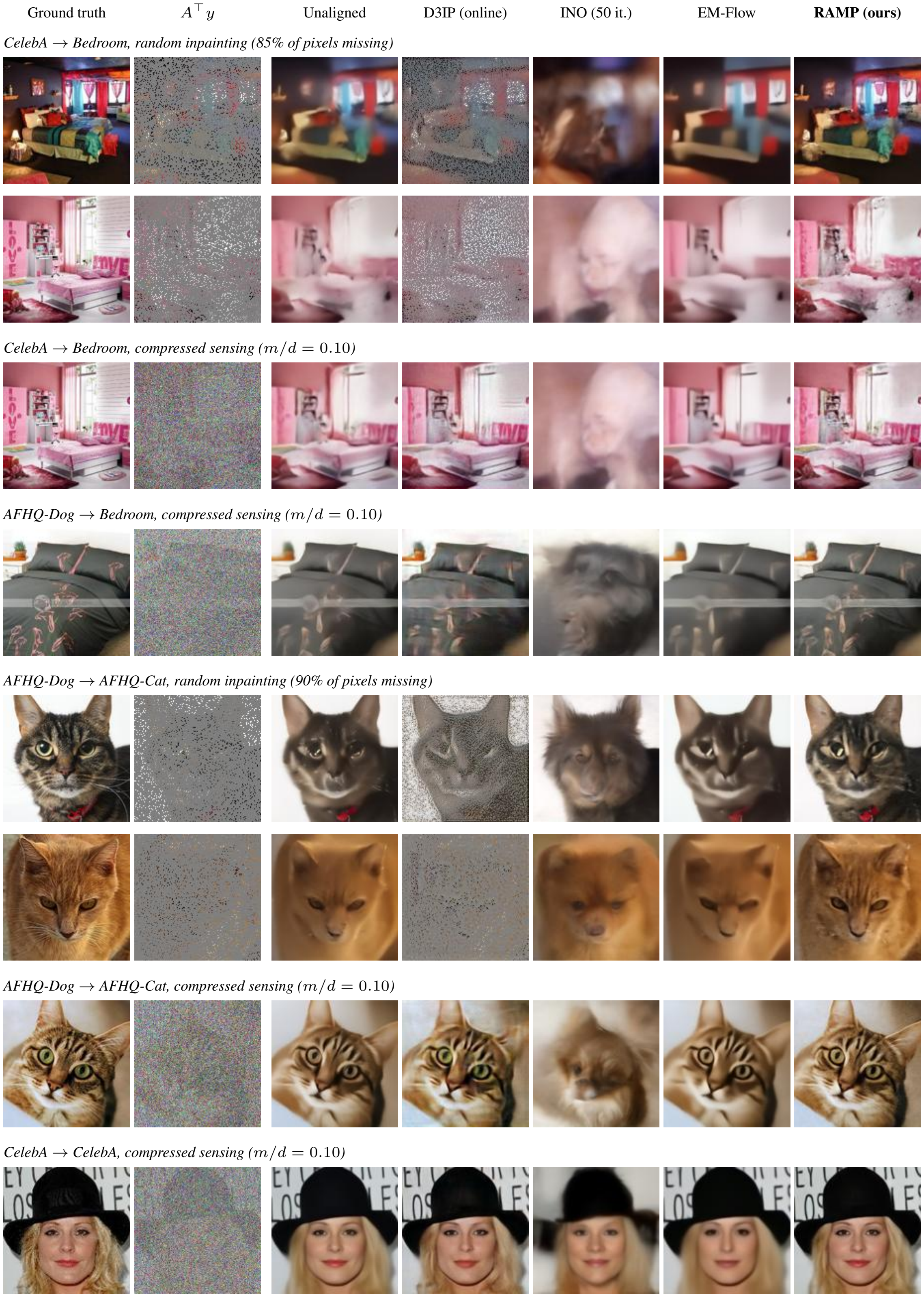

\centering
\renewcommand{\QualW}{0.118\textwidth}%
\setlength{\tabcolsep}{1pt}
\renewcommand{\arraystretch}{1}
\begin{tabular}{c@{\hspace{2pt}}c@{\hspace{5pt}}ccccc}
\QualHead{Unaligned}
\QualProb{CelebA $\rightarrow$ Bedroom, random inpainting (85\% of pixels missing)}
\QualRows{face2bed_RI}{pnp}{ramp_pnp}{0003,0001}
\QualProb{CelebA $\rightarrow$ Bedroom, compressed sensing ($m/d=0.10$)}
\QualRows{face2bed_CS}{pnp}{ramp_pnp}{0001}
\QualProb{AFHQ-Dog $\rightarrow$ Bedroom, compressed sensing ($m/d=0.10$)}
\QualRows{dog2bed_CS}{pnp}{ramp_pnp}{0008}
\QualProb{AFHQ-Dog $\rightarrow$ AFHQ-Cat, random inpainting (90\% of pixels missing)}
\QualRows{dog2cat_RI}{pnp}{ramp_pnp}{0001,0006}
\QualProb{AFHQ-Dog $\rightarrow$ AFHQ-Cat, compressed sensing ($m/d=0.10$)}
\QualRows{dog2cat_CS}{pnp}{ramp_pnp}{0007}
\QualProb{CelebA $\rightarrow$ CelebA, compressed sensing ($m/d=0.10$)}
\QualRows{face2face_CS}{pnp}{ramp_pnp}{0002}
\end{tabular}
\caption{Full reconstructions of the natural images of Figure~\ref{fig:qual_zoom_natural} (PnP-Flow solver).}
\label{fig:qual_zoom_natural_full}
\end{figure*}

\begin{figure*}[p]
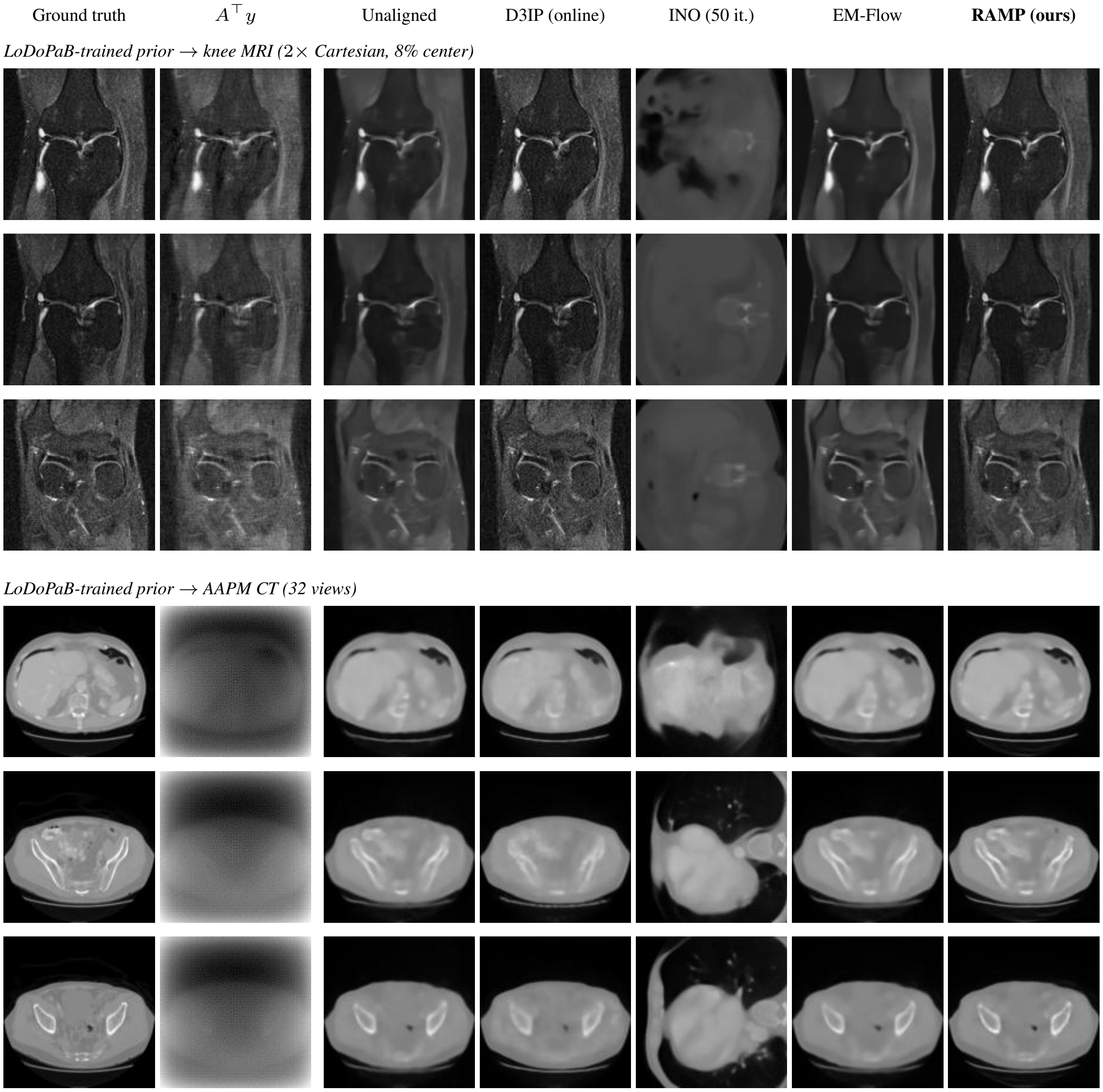

\centering
\renewcommand{\QualW}{0.118\textwidth}%
\setlength{\tabcolsep}{1pt}
\renewcommand{\arraystretch}{1}
\begin{tabular}{c@{\hspace{2pt}}c@{\hspace{5pt}}ccccc}
\QualHead{Unaligned}
\QualProb{LoDoPaB-trained prior $\rightarrow$ knee MRI ($2\times$ Cartesian, 8\% center)}
\QualRows{mri_knee}{pnp}{ramp}{0001,0000,0002}
\noalign{\vspace{3pt}}
\QualProb{LoDoPaB-trained prior $\rightarrow$ AAPM CT (32 views)}
\QualRows{ct_lodopab}{pnp}{ramp}{0000,0006,0009}
\end{tabular}
\caption{Full reconstructions of the knee MRI and CT slices of Figure~\ref{fig:qual_zoom_medical}.}
\label{fig:qual_zoom_medical_full}
\end{figure*}

\end{document}